%% file: main.tex
\pdfoutput=1
\documentclass[]{TEAI}

\usepackage{amsmath,amssymb}
\usepackage{graphicx}
\usepackage{booktabs}
\usepackage{multirow}
\usepackage{xcolor}
\usepackage{colortbl}
\usepackage{url}
\usepackage{algorithm}
\usepackage{algpseudocode}
\usepackage{catchfile}
\pdfglyphtounicode{ij}{0069 006A}

\hypersetup{pdftitle={Resume, Don't Restart: Replanning without Progress Regression in Action-Chunked Robot Policies}, pdfauthor={Weijue Bu, Jingfeng Zhang, Jilong Wang, Qiheng Lyu, Xingjun Ma}}

\newtheorem{proposition}{Proposition}
\crefname{proposition}{Proposition}{Propositions}
\newtheorem{corollary}{Corollary}
\crefname{corollary}{Corollary}{Corollaries}\Crefname{corollary}{Corollary}{Corollaries}
\newtheorem{assumption}{Assumption}
\crefname{assumption}{Assumption}{Assumptions}\Crefname{assumption}{Assumption}{Assumptions}
\crefname{figure}{Fig.}{Figs.}\Crefname{figure}{Fig.}{Figs.}
\crefname{table}{Table}{Tables}\Crefname{table}{Table}{Tables}
\crefname{section}{Section}{Sections}\Crefname{section}{Section}{Sections}
\crefname{subsection}{Section}{Sections}\Crefname{subsection}{Section}{Sections}
\crefname{subsubsection}{Section}{Sections}\Crefname{subsubsection}{Section}{Sections}
\crefname{appendix}{Appendix}{Appendices}\Crefname{appendix}{Appendix}{Appendices}
\crefname{subappendix}{Appendix}{Appendices}\Crefname{subappendix}{Appendix}{Appendices}
\crefformat{equation}{(#2#1#3)}\Crefformat{equation}{Eq.~(#2#1#3)}
\crefmultiformat{equation}{(#2#1#3)}{ and~(#2#1#3)}{, (#2#1#3)}{, and~(#2#1#3)}
\newlength{\figcol}
\AtBeginDocument{\setlength{\figcol}{0.618\textwidth}}  %
\newcommand{\K}{s}
\newcommand{\piofive}{$\pi_{0.5}$}
\newcommand{\pizero}{$\pi_0$}
\newcommand{\Acur}{A_{\mathrm{cur}}}
\newcommand{\Anew}{A_{\mathrm{new}}}
\newcommand{\best}[1]{\textbf{#1}}
\newcommand{\secbest}[1]{\underline{#1}}
\newcommand{\na}{--}

\definecolor{sosnavy}{HTML}{1F3B73}
\definecolor{sosrow}{HTML}{E3EAF6}
\definecolor{sumcol}{HTML}{F3F4F6}

\definecolor{termcol}{HTML}{1B5AD7}
\newcommand{\newterm}[1]{\textcolor{termcol}{\textbf{#1}}}
\definecolor{crorange}{HTML}{D0652C}
\definecolor{crblue}{HTML}{2B7BBA}
\title{{\fontsize{25}{30}\selectfont\raisebox{-0.18em}{\includegraphics[height=1.05em]{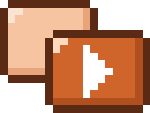}}\hspace{0.35em}\textsc{{\color{crorange}Resume}, Don't {\color{crblue}Restart}}}\\[3.5mm]
{\fontsize{15.5}{19}\selectfont Replanning without Progress Regression\\in Action-Chunked Robot Policies}}

\author{
    Weijue Bu\textsuperscript{1,2},
    Jingfeng Zhang\textsuperscript{1,2,$\dagger$},
    Jilong Wang\textsuperscript{3},
    Qiheng Lyu\textsuperscript{3},
    Xingjun Ma\textsuperscript{1,2}

}
\affiliation[1]{\mbox{Institute of Trustworthy Embodied AI, Fudan University}}
\affiliation[2]{\mbox{Shanghai Key Laboratory of Multimodal Embodied AI}}
\affiliation[3]{\mbox{Moore Threads Academy}}

\abstract{\input{chapters/00_front/abstract-jf.tex}}
\checkdata[Project page]{\url{https://muqy1818.github.io/chunkresume}}

\makeatletter
\let\teai@figure\figure \let\teai@endfigure\endfigure
\renewenvironment{figure}[1][]{\teai@figure[!htbp]}{\teai@endfigure}
\let\teai@table\table \let\teai@endtable\endtable
\renewenvironment{table}[1][]{\teai@table[!htbp]}{\teai@endtable}
\renewenvironment{figure*}[1][]{\teai@figure[!htbp]}{\teai@endfigure}
\renewenvironment{table*}[1][]{\teai@table[!htbp]}{\teai@endtable}
\makeatother

\begin{document}
\maketitle
\vspace{-4mm}%
\renewcommand{\thefootnote}{}
\footnotetext{$^\dagger$Correspondence to: Jingfeng Zhang \textless\texttt{zjf@fudan.edu.cn}\textgreater.}
\renewcommand{\thefootnote}{\arabic{footnote}}

\makeatletter\teai@figure[tp]\makeatother
\centering
\includegraphics[width=\textwidth]{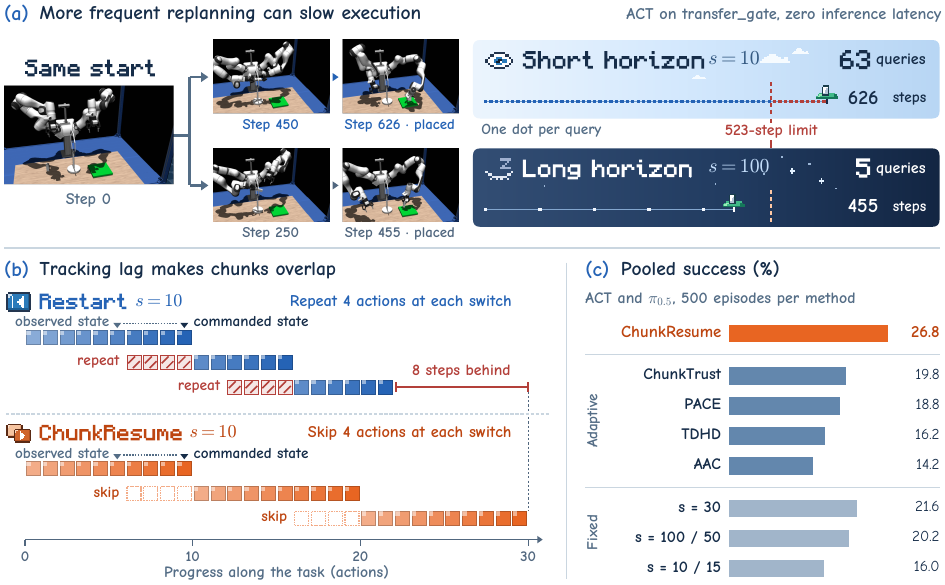}
\caption{\input{chapters/00_front/teaser_caption.tex}}
\label{fig:teaser}
\makeatletter\teai@endfigure\makeatother

\section{Introduction}

Action chunking has become a prevalent paradigm for deploying learned visuomotor policies on robots~\cite{zhao2023learning,chi2023diffusion,black2024vision,black2025real}. Action Chunking with Transformers (ACT)~\cite{zhao2023learning}, Diffusion Policy~\cite{chi2023diffusion} and vision-language-action (VLA) models such as $\pi_0$ and \piofive~\cite{black2024vision,physicalintelligence2025vision} all predict a chunk of future actions from one observation. Predicting chunks keeps consecutive actions temporally consistent and allows the policy to run at a lower rate than the controller~\cite{zhao2023learning,chi2023diffusion,black2025real}. At each control step, the robot executes one action of the chunk, i.e., a command that gives the target joint positions for this control step. After executing a fixed number of actions of the chunk, i.e., the execution horizon~\cite{black2025real}, the robot queries the policy with a new observation, i.e., it replans, and then switches from the current chunk to the new chunk. In particular, standard chunk execution starts the new chunk at its first action, i.e., it \newterm{restarts} the new chunk at every switch. Notably, a shorter execution horizon lets the robot replan more often and thus improves its responsiveness to new observations.

However, we identify an overlooked phenomenon at chunk switches, which we term \newterm{progress regression}. At every switch, the robot executes previously commanded actions again, so replanning more often can make the robot slower. For example, we run ACT~\cite{zhao2023learning} twice on the \texttt{transfer\_gate} task of DuoBench~\cite{duobench} from the same initial state with ideally zero inference latency (\cref{fig:teaser}a). The robot needs 626 control steps with a short execution horizon of 10 actions, which exceeds the limit of 523 control steps for this task, but only 455 control steps with a long execution horizon of 100 actions. As \cref{fig:teaser}b shows, the slowdown arises at the switches. Progress regression originates from the physical dynamics of the actuators. A position actuator moves a joint only while the measured joint position differs from the commanded one~\cite{siciliano2009robotics}, so the observed state, i.e., the measured joint positions, lags behind the commanded state. Since the policy predicts each new chunk from this lagging observed state, the new chunk starts with previously commanded actions, and a restart executes them again. Progress regression therefore persists even at ideally zero inference latency, and the inference latency of a practical policy makes the regression even larger. Consequently, a shorter execution horizon leads to more restarts and a longer completion time, so the robot can exceed the step limit of the task and fail.

Existing methods for executing action chunks do not consider progress regression or the tracking lag of the actuators that causes it, and they form three branches (\cref{fig:routes} and \cref{tab:routes}). First, latency compensation methods~\cite{black2025real,wang2026remac,tang2026vlash,yu2026freebar,chen2026same,pan2026core}, such as real-time chunking (RTC)~\cite{black2025real}, address the inference latency. They make each new chunk continue the actions that the robot executes during inference, so they have no inference latency to compensate at ideally zero latency. Second, smooth execution methods~\cite{liu2024bidirectional,zhan2026seam,liu2026legato} address sudden changes of the command between consecutive chunks. Third, adaptive execution methods~\cite{nie2026pace,huang2026chunktrust,liang2026adaptive} improve the responsiveness to new observations by choosing the execution horizon at each query. Smooth and adaptive execution thus change how and when the robot switches to a new chunk without considering the tracking lag of the actuators, so the robot still repeats previously commanded actions at switches. Progress regression therefore remains in all three branches, even at ideally zero inference latency.

To address this issue, we propose ChunkResume, a training-free execution strategy that preserves task progress at chunk switches. ChunkResume \newterm{resumes} each new chunk instead of restarting it, i.e., the robot skips the previously commanded actions at the start of this chunk. Chunk alignment finds the number of actions to skip by comparing the new chunk with the current chunk. Before the current chunk runs out, ChunkResume also decides at each query whether to switch, and it switches early only under one of two conditions. First, the plan of the policy changes, i.e., the new chunk does not match the current chunk at any shift, which chunk alignment also detects. Without such a plan change, the new chunk only repeats the current chunk from a few actions back, so ChunkResume keeps the current chunk. Second, the robot loses track of its commands, for example when a heavy load holds back the arms. Tracking alignment detects this tracking loss by comparing the commanded states with the observed states, and ChunkResume then switches and skips fewer actions, since the arms have not reached the later commands. ChunkResume therefore queries the policy as often as a short execution horizon but avoids most of the regression.

Experiments on two simulated benchmarks and a real arm show that ChunkResume makes the robot both faster and more successful. In full episodes of five bimanual DuoBench tasks~\cite{duobench} with ACT and \piofive{}, it achieves the highest total success rate among fixed execution horizons and applicable adaptive baselines (\cref{sec:compare}). On a real arm running \piofive{} on stationary and turntable cube-packing tasks, combining ChunkResume with RTC removes most of the regression and finishes both tasks about two seconds sooner than RTC alone in successful trials (\cref{sec:real}). On the ALOHA benchmark~\cite{zhao2023learning} with ACT and \pizero{}, ChunkResume raises the success over restarting at execution horizons of 20 or fewer actions (\cref{sec:aloha}). Under asynchronous inference, it keeps its success rate on ACT and speeds up RTC on \piofive{} (\cref{sec:async}). From the same saved simulator states, it recovers at least 90\% of the speed gap between short and long execution horizons while reacting to scene changes much faster than a long horizon (\cref{sec:analysis}).
\makeatletter\let\teai@section\section\renewcommand{\section}{\FloatBarrier\teai@section}\makeatother
\section{Related Work}
\label{sec:related}

\begin{figure*}[t]
\centering
\includegraphics[width=\textwidth]{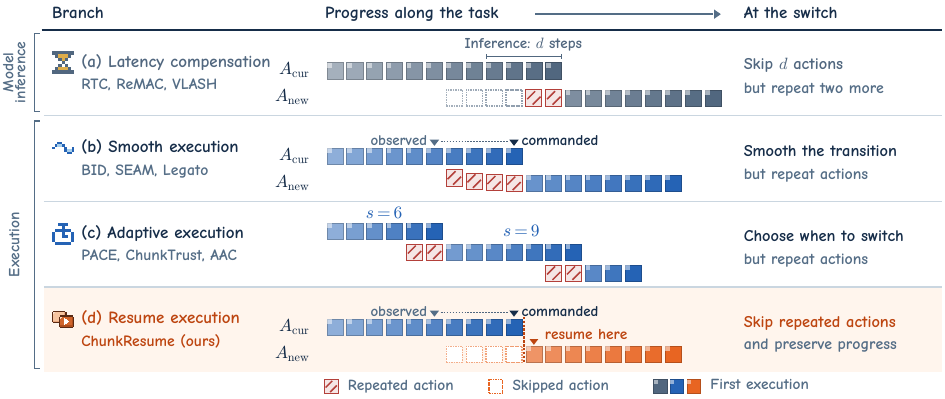}
\caption{Branches of methods for executing action chunks, grouped by the level at which they act. Each square is one action, placed by its position along the task. (a)~At the level of model inference, latency compensation generates the new chunk so that it continues the $d$ actions that the robot executes during inference. (b)~Smooth execution connects the new chunk smoothly to the current chunk, and (c)~adaptive execution chooses when to switch, but both still repeat previously commanded actions at switches. (d)~The observed state lags behind the commanded state, so the new chunk $\Anew$ starts behind the current chunk $\Acur$, and ChunkResume resumes $\Anew$ at the action that matches the current command.}
\label{fig:routes}
\end{figure*}

\begin{table*}[t]
\centering
\caption{Execution strategies in \cref{fig:routes}. The last column compares progress at zero inference latency on an unchanged plan. Resuming preserves progress when the resume index matches the number of repeated actions.}
\label{tab:routes}
\footnotesize
\setlength{\tabcolsep}{5pt}
\renewcommand{\arraystretch}{1.18}
\begin{adjustbox}{max width=\textwidth}
\begin{tabular}{@{}l l l l l@{}}
\toprule
\textbf{Branch} & \textbf{Methods} & \textbf{Acts on} & \textbf{Motivation} & \textbf{At zero inference latency} \\
\midrule
Latency compensation & RTC~\cite{black2025real}, ReMAC~\cite{wang2026remac}, VLASH~\cite{tang2026vlash} & model inference & inference latency & regression can persist \\
Smooth execution & BID~\cite{liu2024bidirectional}, SEAM~\cite{zhan2026seam}, Legato~\cite{liu2026legato} & execution & sudden command changes & regression can persist \\
Adaptive execution & PACE~\cite{nie2026pace}, ChunkTrust~\cite{huang2026chunktrust}, AAC~\cite{liang2026adaptive} & execution & responsiveness & regression can persist \\
\rowcolor{sosrow}\textbf{Resume execution} & \textbf{ChunkResume (ours)} & \textbf{execution} & \textbf{progress regression} & \textbf{progress is preserved} \\
\bottomrule
\end{tabular}
\end{adjustbox}
\vspace{-0.6em}
\end{table*}

Prior methods for executing action chunks intervene at one of two levels, model inference or execution, and form three branches (\cref{fig:routes} and \cref{tab:routes}). Latency compensation acts mainly on model inference, smooth execution acts mainly on execution to change how consecutive chunks connect, and adaptive execution acts on execution to change when the robot switches. ChunkResume also acts on execution, but it addresses progress regression, which none of the three branches considers. It decides at which action of the new chunk the robot continues, so it can be combined with latency compensation (\cref{sec:async}). Beyond execution strategies, other methods reduce the mismatch between commands and observed states by changing the policy or its training~\cite{lee2026taming,li2026beyond,kim2026time}, whereas ChunkResume leaves the policy unchanged.

\textbf{Latency compensation.} Latency compensation methods compensate the delay between an observation and the execution of its actions. With asynchronous inference, the robot keeps executing the current chunk during the $d$ control steps of inference, so the first $d$ actions of the new chunk are outdated when the policy returns the chunk. To address this, \citet{black2025real} proposed RTC, which guides the sampling of the new chunk so that its first $d$ actions match the $d$ executed actions, and the robot then continues with the remaining actions of the new chunk. This guidance adds computation to every query, so several methods made latency compensation cheaper. \citet{wang2026remac} proposed ReMAC, which moves the compensation into training by fine-tuning the policy on masked action chunks, and \citet{yu2026freebar} proposed FreeBar, which replaces the guidance by a closed-form projection that is also less sensitive to its parameters. Instead of guiding the sampling, \citet{tang2026vlash} proposed VLASH, which conditions the policy on the robot state predicted for the end of inference, and \citet{jiang2026futurertc} similarly proposed FutureRTC, which predicts both the robot state and the camera image at the time of execution. Other methods compensate the latency at execution without changing the new chunk. \citet{chen2026same} proposed PTS, which enters each new chunk at the progress that the robot made during inference, and \citet{pan2026core} proposed CoRe-VLA, which matches the joint positions measured during inference to a prefix of the new chunk. UMI~\cite{chi2024universal} similarly discards the actions that fall within a fixed execution latency of the robot calibrated offline, without modeling the tracking lag that varies with the dynamics. All of these methods address inference latency or a fixed offline execution delay, and none of them considers the dynamic tracking lag of the actuators.

\textbf{Smooth execution.} Smooth execution methods remove sudden changes of the command between consecutive chunks. A policy that samples its actions, such as a diffusion or flow policy, may produce consecutive chunks that follow different modes, so the command can change suddenly at a switch. To mitigate such changes, these methods act at one of three places: the output of the policy, the new chunk itself, or the controller. At the output of the policy, \citet{zhao2023learning} introduced temporal ensembling in ACT, which queries the policy at every control step and executes the weighted average of all actions that the overlapping chunks predict for the current control step. To reduce the query rate of temporal ensembling, \citet{liu2024bidirectional} proposed Bidirectional Decoding (BID), which samples several chunks at each query and selects the chunk that is most consistent with the previous one. At the new chunk itself, several methods shape the chunk so that it continues the previous one. \citet{zhan2026seam} proposed SEAM, which guides the sampling toward this continuation, \citet{nomura2026smooth} represented each chunk by movement primitives that pass through a point of the previous chunk, and \citet{wang2026cmap} regenerated only the unreliable parts of a chunk from the history of executed actions. \citet{liu2026legato} moved this continuation into training with Legato, which trains the policy to continue the actions that are already being executed. Similarly, \citet{park2026robust} shifted the new chunk to align only the end-effector pose with the end of the previous chunk, and \citet{nai2026humi} proposed HuMI, which relies on relative end-effector chunks defined from the previous target pose instead of the measured pose. At the controller, \citet{osa2026control} smoothed the commands, which also applies to policies that do not sample their actions. These methods address command continuity rather than progress regression from actuator tracking lag, and either repeat commanded actions or modify the action representation, sampling or training.

\textbf{Adaptive execution.} Adaptive execution methods also act on execution, but they choose the execution horizon $\K$ at each query to improve the responsiveness to new observations. A long execution horizon keeps consecutive actions consistent, whereas a short one responds faster to new observations, as analyses of open-loop chunk execution show~\cite{lazzati2026action,zeng2026revisiting}. Since the best trade-off changes over a task, these methods set $\K$ from a signal that is available at each query, either the predicted chunk itself or the reliability of the prediction. Based on the predicted chunk itself, \citet{nie2026pace} proposed PACE, which executes the predicted chunk up to the first valley of its joint speed, i.e., up to the end of the current movement. Based on the reliability of the prediction, AAC~\cite{liang2026adaptive} and DVAC~\cite{feng2026denoising} measure the spread of several sampled chunks or of the denoising steps, TDHD~\cite{su2026trajectory} measures the divergence between two chunks predicted from perturbed inputs, and ChunkTrust~\cite{huang2026chunktrust} combines the joint speed across the switch with the stability of the denoising process. Other methods read this reliability from the attention of the action expert~\cite{wang2026vla}, from the sensitivity of the policy to its observation~\cite{park2026spatial} or from the agreement between several predicted futures~\cite{li2026commit}. A few related methods adapt the horizon by extending or reusing the remaining actions of the current chunk. They keep long chunks while these chunks remain reliable~\cite{yu2026switch}, update the remaining actions with new observations~\cite{sun2026staircase} or reuse them to save policy queries~\cite{kwon2026dont}. All of these methods decide when to switch for responsiveness without considering actuator tracking lag, so every switch to a new chunk still repeats previously commanded actions.
\section{Method}
\label{sec:method}

To compensate for the tracking lag of the arm, ChunkResume estimates how many actions each new chunk repeats and how well the arm follows its commands. It then decides whether to switch to the new chunk and at which action to resume it. \Cref{sec:setting} defines the notation, \cref{sec:mech} derives the number of repeated actions, and \cref{sec:sos} describes ChunkResume.

\subsection{Preliminaries}
\label{sec:setting}

\Cref{tab:symbols} lists the core symbols, which mostly follow RTC~\cite{black2025real}.

\textbf{States and actions.} A robot with $n$ arm joints executes one action at each control step $t = 0, 1, 2, \dots$. Each action specifies absolute joint positions and may also include gripper targets. The commanded state $q^{\mathrm{cmd}}_t \in \mathbb{R}^n$ consists of the $n$ arm joint targets in the action, and the observed state $q^{\mathrm{obs}}_t \in \mathbb{R}^n$ consists of the joint positions measured at the end of step $t$.

\textbf{Policy and chunks.} At a query, the policy takes camera images and the latest observed state as input and predicts a chunk $A = (A[0], A[1], \dots, A[H-1])$, i.e., an ordered sequence of $H$ actions, where $H$ is the prediction horizon. The robot queries the policy again after $\K$ control steps with $1\le\K\le H$, where $\K$ may differ between queries. The current chunk $\Acur$ is the chunk that the robot executes, and the new chunk $\Anew$ is the latest prediction. The index $i$ points to the next action in $\Acur$, and the index $j$ points to an action in $\Anew$. Both indices range from $0$ to $H-1$.

\textbf{Restarting and resuming.} Once the policy returns $\Anew$, the robot either keeps the current chunk and executes $\Acur[i]$ or switches to the new chunk and executes $\Anew[j]$. A switch \emph{restarts} the new chunk if it begins at the first action, i.e., $j=0$, and \emph{resumes} the new chunk if it skips the first $j>0$ actions. Standard chunk execution~\cite{zhao2023learning} restarts the new chunk at every query, so $\K$ is also its execution horizon.

\textbf{Latency and lag.} Two delays separate the observation of the policy from the commands of the robot. The inference latency $d$ is the number of control steps that the robot executes during inference, with $d=0$ if the robot waits for the prediction. The tracking lag $\ell$ is the number of control steps by which the observed state trails the commanded state. We call their sum $\delta=\ell+d$ the chunk lag, since the new chunk starts $\delta$ actions behind the current chunk when the plan stays the same (Proposition~\ref{prop:regress}). Latency compensation~\cite{black2025real} accounts for the first delay and begins the new chunk at $j=d$.

\begin{table}[t]
\centering
\caption{Core symbols. \Cref{tab:allsymbols} in Appendix~\ref{app:symbols} lists all symbols of the paper.}
\label{tab:symbols}
\footnotesize
\setlength{\tabcolsep}{4pt}
\begin{tabular}{@{}ll@{}}
\toprule
Symbol & Meaning \\
\midrule
$q^{\mathrm{cmd}}_t, q^{\mathrm{obs}}_t$ & commanded and observed arm joint positions at control step $t$ (radians) \\
$\Acur$, $\Anew$ & current chunk and new chunk \\
$H$, $\K$ & number of actions in a chunk and number of control steps between queries \\
$i$, $j$ & index of the next action in $\Acur$ and index of an action in $\Anew$ \\
$d$, $\ell$, $\delta$ & inference latency, tracking lag and chunk lag $\delta=\ell+d$ (control steps) \\
\midrule
$\hat\delta$, $\hat\lambda$ & estimated chunk lag and estimated tracking lag (control steps) \\
$r_{\mathrm{track}}$, $r_{\mathrm{plan}}$ & tracking residual (radians) and plan residual (dimensionless) \\
$\epsilon$, $c$ & thresholds for $r_{\mathrm{track}}$ and $r_{\mathrm{plan}}$ \\
$w$, $J$ & window length and search limit of both alignments (control steps) \\
\bottomrule
\end{tabular}
\vspace{-1em}
\end{table}
 \subsection{Progress Regression}
\label{sec:mech}

Restarting a new chunk can repeat previous commands even at zero inference latency. The repetition arises from the tracking lag. This lag determines how many actions one restart repeats and how many additional control steps the robot needs over repeated restarts.

\begin{figure}[t]
\centering
\includegraphics[width=\figcol]{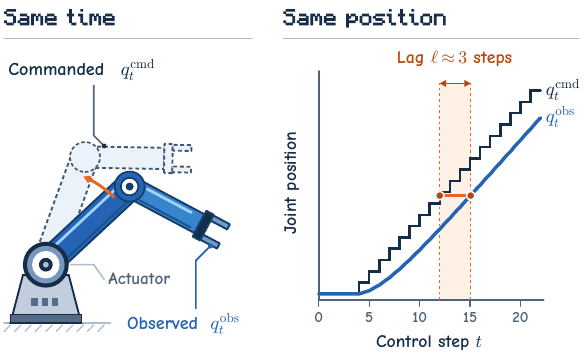}
\caption{Tracking lag of a position actuator. Left: at the same control step, the commanded and observed joint positions differ by an angle. Right: the joint reaches the same angle as the command about three control steps later. This horizontal separation of the two curves gives the tracking lag $\ell$ in control steps.}
\label{fig:jointlag}
\end{figure}

\textbf{Tracking lag.} During steady movement, a joint trails its command even at zero inference latency. The reason is that a position actuator overcomes damping only while the commanded and observed joint positions differ~\cite{siciliano2009robotics}. At a constant command velocity, this difference in angle is also constant and therefore corresponds to a steady delay (\cref{fig:jointlag}). The tracking lag $\ell$ expresses this delay in control steps, i.e., the observed state at the end of step $t$ is close to $q^{\mathrm{cmd}}_{t-\ell}$. Appendix~\ref{app:cost} derives the delay from the actuator dynamics and compares it with measurements from all 14 arm joints in the benchmark tasks.

\textbf{Regression at one restart.} The policy predicts each new chunk from the observed state, whereas the commands have already advanced $\ell$ steps further. If the plan stays the same, the new chunk therefore begins with actions that the robot has already executed.

\begin{assumption}[Under the same plan]
\label{asm:plan}
The current chunk and the new chunk follow the same plan. For a query at which $\Acur[i]$ is the next action and at least $\ell+1$ consecutive actions of $\Acur$ have been executed, the new chunk continues this plan from the observed state, i.e., $\Anew[j]=\Acur[i-\ell+j]$ for all $j\ge 0$ with $i-\ell+j<H$.
\end{assumption}

This assumption describes a static scene in which the policy continues its movement from the observed state. It does not hold when the scene changes, for example when an object moves, or when the policy starts ahead of the observed state. \Cref{sec:mechexp} measures the resulting repetition on trained policies.

\begin{proposition}[Progress regression]
\label{prop:regress}
Under \cref{asm:plan}, the first $\delta=\ell+d$ actions of $\Anew$ repeat the last $\delta$ commands that the robot issued before the policy returned $\Anew$.
\end{proposition}

The proof can be found in Appendix~\ref{app:proofs}. The robot issues $\ell$ of these commands before the query and $d$ during inference. A restart thus moves the commands back by $\delta$ actions along the plan. Progress regression persists at zero inference latency, where $\delta=\ell$, and latency compensation still leaves $\ell$ repeated actions.

\begin{corollary}[Cost of restarts]
\label{cor:cost}
Consider a task that ideally takes $T$ control steps, i.e., without progress regression. Suppose that the robot restarts $K$ times during the task, that \cref{asm:plan} holds at every restart, and that each restart repeats exactly $\delta$ actions after more than $\delta$ control steps on the previous chunk. The robot then needs
\begin{equation}
N = T + \delta K
\label{eq:total}
\end{equation}
control steps to complete the task.
\end{corollary}

The proof can be found in Appendix~\ref{app:proofs}. The repeated actions add up over successive restarts, so a robot that restarts more frequently needs more control steps to complete the same task. For example, consider a task with $T=60$ and $\delta=4$ in which the robot restarts after every ten control steps. The robot advances by ten actions before the first restart and by only six actions after each restart. It therefore restarts nine times and needs $96$ control steps instead of $60$.
 \subsection{ChunkResume}
\label{sec:sos}

When the plan stays the same, skipping the $\delta$ repeated actions continues the plan at the intended next action, i.e., $\Anew[\delta]=\Acur[i]$ (Proposition~\ref{prop:regress}). In practice, however, $\delta$ is unknown and the plan may change. The robot cannot observe $\delta$ directly, and its value varies with the load, the actuators and the inference latency. The plan changes, for example, when an object moves or when a grasp fails and the policy tries again. For each new chunk, ChunkResume therefore decides whether to switch to this chunk and, if so, where to resume it.

\begin{figure*}[t]
\centering
\includegraphics[width=\textwidth]{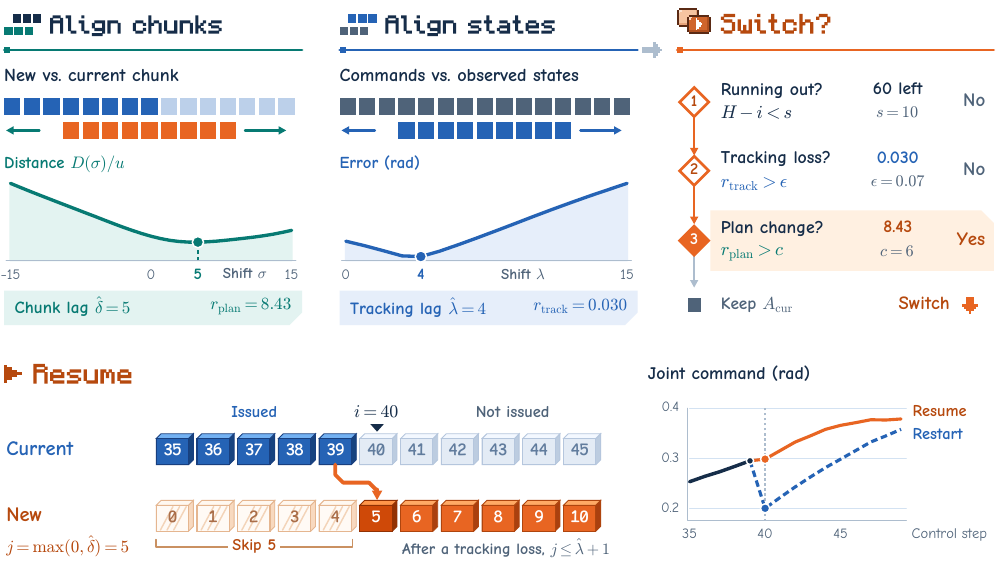}
\caption{ChunkResume at one query of ACT on \texttt{transfer\_gate}. Chunk alignment: the new chunk matches the current chunk best at a shift of five actions, so the estimated chunk lag is $\hat\delta=5$, and the distance that remains gives $r_{\mathrm{plan}}=8.43$. Tracking alignment: the observed states match the commands from four control steps earlier, so the estimated tracking lag is $\hat\lambda=4$, and the error that remains gives $r_{\mathrm{track}}=0.030$ radians (rad). Whether to switch: the current chunk has $H-i=60$ actions left and the arm follows its commands, but $r_{\mathrm{plan}}$ exceeds the threshold $c=6$, so this plan change triggers a switch. Where to resume: the robot executes $\Anew[5]$ after $\Acur[39]$. The plot at the bottom right compares resuming with restarting the same chunk.}
\label{fig:method}
\end{figure*}

\textbf{Overview.} ChunkResume first computes four quantities from two alignments and then uses them for both decisions (\cref{fig:method}). Chunk alignment compares the new chunk with the current chunk. It gives the \emph{estimated chunk lag} $\hat\delta$, which tells by how many actions the new chunk starts behind the current chunk, and the \emph{plan residual} $r_{\mathrm{plan}}$, which measures how much the plan has changed. Tracking alignment compares the commanded states with the observed states. It gives the \emph{estimated tracking lag} $\hat\lambda$, which tells by how many control steps the arm trails its commands, and the \emph{tracking residual} $r_{\mathrm{track}}$, which measures the error that this lag does not explain. Both alignments follow time-delay estimation~\cite{knapp1976generalized}, which shifts one signal along another and takes the shift with the best match as the delay.

\textbf{Chunk alignment.} Under the same plan, $\Anew[j]=\Acur[i-\delta+j]$, so the distance between the two chunks is zero at a shift of $\delta$ actions. Chunk alignment therefore computes the distance $D(\sigma)$ at every shift $\sigma$ in a search range $S$. The best shift gives the estimated chunk lag, and the smallest distance gives the plan residual,
\begin{equation}
\hat\delta = \arg\min_{\sigma\in S} D(\sigma),
\quad
r_{\mathrm{plan}} = \frac{1}{u}\min_{\sigma\in S} D(\sigma),
\quad
D(\sigma) = \frac{1}{h_\sigma}\sum_{j=0}^{h_\sigma-1} \big\| \bar A_{\mathrm{new}}[j] - \bar A_{\mathrm{cur}}[i-\sigma+j] \big\|_2 .
\label{eq:align}
\end{equation}
Here, $\bar A$ denotes a chunk in the normalized action space of the policy, $S$ contains the integer shifts with $|\sigma|\le J$ at which the two chunks overlap, and $h_\sigma\le w$ is the number of overlapping actions within a window of $w$ actions. The two results have different meanings. The estimated chunk lag $\hat\delta$ is a number of actions and tells how many actions the new chunk repeats. The plan residual $r_{\mathrm{plan}}$ is the distance that remains after the best shift and tells whether the two chunks still follow the same plan. The unit $u$ is the median distance between consecutive normalized actions in the chunks that the policy predicts, i.e., the distance of one typical action. It is computed once per policy and benchmark before the evaluation (Appendix~\ref{app:gate}). A plan residual of 6 thus means that the two chunks still differ by the distance of six typical actions after the best shift.

\par\vskip 0pt plus 8\baselineskip\penalty-250\vskip 0pt plus -8\baselineskip %
Two predictions of the same plan are rarely identical, so we ask how much they may differ before chunk alignment returns a wrong lag. Let $\eta$ be the largest distance between an action of the new chunk and the action that it repeats, and let $\gamma$ be the smallest distance between the repeated actions and the current chunk at any other shift,
\begin{equation*}
\eta = \max_{0\le j<w} \big\| \bar A_{\mathrm{new}}[j] - \bar A_{\mathrm{cur}}[i-\delta+j] \big\|_2 ,
\quad
\gamma = \min_{\sigma\in S,\,\sigma\neq\delta} \frac{1}{h_\sigma}\sum_{j=0}^{h_\sigma-1} \big\| \bar A_{\mathrm{cur}}[i-\delta+j] - \bar A_{\mathrm{cur}}[i-\sigma+j] \big\|_2 .
\end{equation*}
Thus $\eta$ measures the difference between the two predictions, and $\gamma$ measures how much the current chunk differs from its own shifted copies.

\begin{proposition}[Robustness of chunk alignment]
\label{prop:align}
Suppose that all $w$ actions are compared at the shift $\delta$, i.e., $\delta\in S$ and $h_\delta=w$. Then $r_{\mathrm{plan}}\le\eta/u$. If, in addition, $\eta<\gamma/2$, then $\hat\delta=\delta$.
\end{proposition}

The proof can be found in Appendix~\ref{app:proofs}. At the shift $\delta$, the distance $D$ is at most $\eta$. The plan residual thus stays small under the same plan, so a large value indicates a plan change. At every other shift, $D$ is at least $\gamma-\eta$. If $\eta<\gamma/2$, the shift $\delta$ therefore has the smallest distance, and chunk alignment finds the exact number of repeated actions.

\textbf{Tracking alignment.} Even during normal movement, the arm trails its commands. To distinguish this lag from a tracking loss, tracking alignment compares the last $w$ observed states with the commanded states at every shift $\lambda$ into the past. The best shift gives the estimated tracking lag, and the error that remains gives the tracking residual,
\begin{equation}
\hat\lambda = \arg\min_{0\le\lambda\le \min(J,t-w)} \sum_{t'=t-w}^{t-1} \big\| q^{\mathrm{cmd}}_{t'-\lambda} - q^{\mathrm{obs}}_{t'-1} \big\|_1 ,
\qquad
r_{\mathrm{track}} = \frac{1}{w}\sum_{t'=t-w}^{t-1} \big\| q^{\mathrm{cmd}}_{t'-\hat\lambda} - q^{\mathrm{obs}}_{t'-1} \big\|_2 ,
\label{eq:resid}
\end{equation}
where $t$ is the control step at which the policy returns the new chunk. The bound $\lambda\le t-w$ ensures that all $w$ commands are available. For $t<w$, ChunkResume skips tracking alignment and the tracking loss test. If the arm moves steadily and follows its commands exactly with a constant tracking lag $\ell$, the estimated tracking lag is $\hat\lambda=\ell+1$ and the residual is $r_{\mathrm{track}}=0$ whenever $\ell+1$ lies in the search range. The additional step arises because the robot reads each observation before issuing the command for that step. Under a heavy load, an error may remain at every shift. The two alignments thus answer different questions. Chunk alignment compares two predictions, so $\hat\delta$ covers both the tracking lag and the inference latency. Tracking alignment compares commands with measurements, so $\hat\lambda$ covers only the tracking lag, and $r_{\mathrm{track}}$ tells in radians whether the arm still follows.

\textbf{Whether to switch.} ChunkResume checks three conditions in order and switches at the first one that holds. This decision also determines the resume index $j$,
\begin{equation}
\begin{cases}
\text{switch at } j=\max(0,\hat\delta) & \text{if } H-i<\K \quad \text{(running out),}\\
\text{switch at } j=\min\big(\max(0,\hat\delta),\,\hat\lambda+1\big) & \text{else if } r_{\mathrm{track}}>\epsilon \quad \text{(tracking loss),}\\
\text{switch at } j=\max(0,\hat\delta) & \text{else if } r_{\mathrm{plan}}>c \quad \text{(plan change),}\\
\text{keep } \Acur & \text{otherwise.}
\end{cases}
\label{eq:resume}
\end{equation}
\emph{Running out} means that the current chunk has too few actions left to last until the next query. \emph{Tracking loss} means that the arm no longer follows its commands, for example when it lifts a heavy load. The new chunk is predicted from the observed state, so switching brings the commands back to the arm. \emph{Plan change} means that the new chunk follows a different plan, for example after an object moves. Since $r_{\mathrm{plan}}$ averages over a window, it also reveals a new plan that shares its first few actions with the current plan and therefore causes no sudden command change at the switch (\cref{sec:related}). If none of the conditions holds, the new chunk only repeats the current plan. ChunkResume then discards it and continues with $\Acur[i]$ until the next query. This decision has only two thresholds, $\epsilon$ and $c$, and \cref{sec:sens} varies both.

\textbf{Where to resume.} ChunkResume skips $\max(0,\hat\delta)$ actions unless a tracking loss triggers the switch. In that case, the arm may still need to perform some of the movements already commanded. Skipping all $\hat\delta$ actions could therefore discard corrections at the start of the new chunk. ChunkResume limits the number of skipped actions to $\hat\lambda+1$, allowing one extra action beyond the estimated tracking lag as a heuristic. After a plan change, $\hat\delta$ remains informative as long as the two plans share their first actions. Since the lag varies with the load and the movement of the arm, ChunkResume updates its estimates at each query. Appendix~\ref{app:gate} gives the pseudocode, the thresholds and the implementation details.
\section{Experiments}
\label{sec:exp}

The experiments show that ChunkResume makes the robot both faster and more successful. We first present the main results in simulation, where \cref{sec:compare} compares ChunkResume with fixed execution horizons and six prior methods on DuoBench, and on a real arm with stationary and moving objects (\cref{sec:real}). The gains extend to a second benchmark with other checkpoints (\cref{sec:aloha}) and to asynchronous inference (\cref{sec:async}). We then analyze ChunkResume itself. \Cref{sec:sens} measures the contribution of each component and the effect of both thresholds, and \cref{sec:analysis} measures speed and responsiveness from identical simulator states. Finally, \cref{sec:insight} explains why short execution horizons fail and traces the lost time to progress regression.

\subsection{Setup}
\label{sec:setup}

\begin{figure*}[t]
\centering
\includegraphics[width=0.86\textwidth]{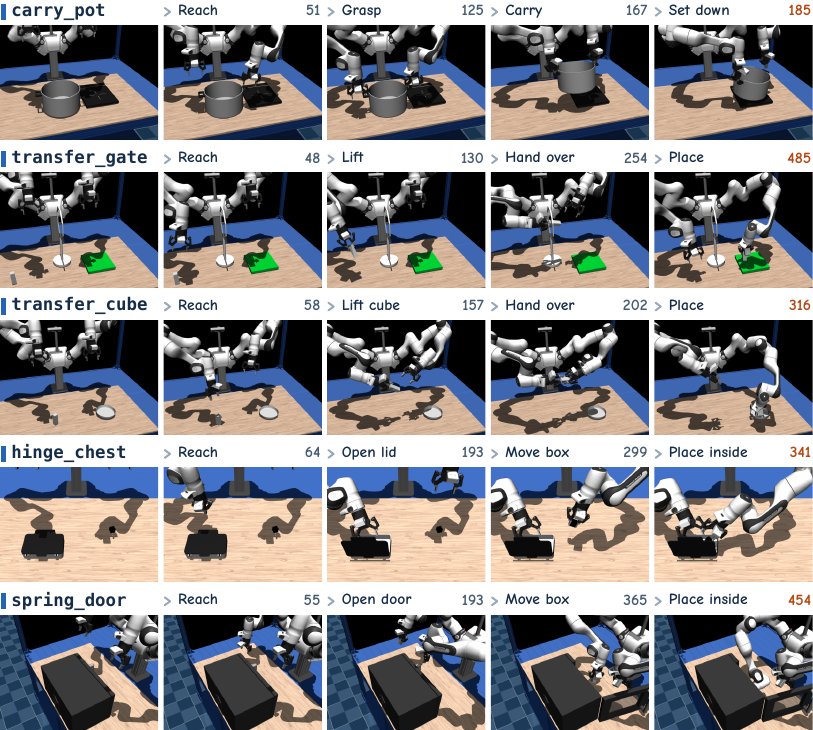}
\caption{The five tasks. One successful episode per task (ACT with ChunkResume, test seeds), from the initial state (left) to completion (right). Numbers give the control step of each frame after the initial state. \texttt{carry\_pot}: reach both handles, lift the pot together, carry it to the stove and set it down. \texttt{transfer\_gate}: pick up the object, pass it through the ring, hand it over, and place it on the mat. \texttt{transfer\_cube}: pick up the cube, bring both grippers onto it, hand it over, and place it at the target. \texttt{hinge\_chest}: one arm opens the chest lid while the other picks up the box, then places it inside. \texttt{spring\_door}: one arm opens the spring-loaded microwave door and holds it while the other places the box inside. The first two tasks are used in the restored-state analysis, the first three in the ablation, and all five in the comparison with other methods.}
\label{fig:tasks}
\end{figure*}

\textbf{Tasks and policies.} We use five bimanual tasks from DuoBench~\cite{duobench} with the step limits published by the benchmark (\cref{fig:tasks}). In the first three tasks, both arms work on one object. In \texttt{carry\_pot} (450 control steps), both arms grasp a pot by its handles, lift it together and set it on the stove. In \texttt{transfer\_gate} (523), one arm passes an object through a ring and hands it to the other arm, which places it on a mat. In \texttt{transfer\_cube} (441), the arms hand a cube from one gripper to the other and place it at the target. For the comparison with other methods, we add two tasks in which the arms work in parallel on different objects. In \texttt{hinge\_chest} (441), one arm opens the lid of a chest while the other picks up a box and places it inside. In \texttt{spring\_door} (807), one arm opens a spring-loaded microwave door and holds it while the other places a box inside. Two FR3 arms are driven by joint-position actuators and always replan together, and the 16-dimensional action holds the absolute joint and gripper positions of both arms. We evaluate the ACT and \piofive{} checkpoints released with the benchmark, with chunks of 100 and 50 actions.

\textbf{Restored simulator states.} To compare execution strategies from the same state, we first run a base rollout and save the full simulator state at the first query after a task phase starts. Each saved state is called a point, and every condition then runs from this point until the end of the phase. We study two phases with ACT. In \emph{co-lifting} in \texttt{carry\_pot}, both arms hold the pot, and in \emph{placement} in \texttt{transfer\_gate}, the receiving arm carries the object to the mat. A run passes when the task reaches the next phase, and in placement any contact of the object with the mat counts. Since repeated runs of one condition from the same point differ by only about two control steps, each condition runs once per point. To separate speed from success, every run continues until 300 control steps after the original step limit, and we score it at both limits.

\textbf{Step limit and metrics.} An episode counts as a success only if it completes the task within the step limit of the benchmark. The primary measure is the number of successes, and the secondary measure is the completion time of successful episodes in control steps. Every simulated episode continues until 300 control steps after the step limit, so that success at this extended limit can also be reported. On restored states, we also measure speed by the share of the mean completion-time gap between $s{=}10$ and $s{=}100$ that a method closes on points where all compared methods pass, so 100\% matches $s{=}100$ and 0\% matches $s{=}10$. Unless stated otherwise, execution is synchronous. A query then costs no control steps, so completion times differ only through how the robot switches between chunks.

\textbf{Parameters of ChunkResume.} We use $w = 10$, $J = 15$, $c = 6$ and $\epsilon = 0.07$\,rad for all tasks and policies. The window $w = 10$ equals the execution horizon of ACT, and $J = 15$ is several times the median regression of four control steps (\cref{sec:mechexp}). The threshold $c$ is selected per policy on development and confirmation seeds (Appendix~\ref{app:gate}), and both policies select $c = 6$. The threshold $\epsilon$ lies between the median residuals with and without a load on development seeds, and the test seeds show the same separation (\cref{sec:sosms}). \Cref{sec:sens} varies both thresholds. Chunk alignment uses all 16 action dimensions of both arms, and tracking alignment uses the 14 arm joints. ChunkResume queries every $\K$ control steps with the default short execution horizon of each policy (10 for ACT, 15 for \piofive{}), so it queries as often as the short-horizon baseline. Appendix~\ref{app:gate} also gives the remaining implementation details and the computation time.

\textbf{Combination with RTC.} On \piofive{}, we also combine ChunkResume with RTC~\cite{black2025real} under asynchronous inference. RTC acts on model inference and ChunkResume acts on execution (\cref{sec:related}), so RTC compensates the latency $d$ and ChunkResume skips the remaining regression. RTC guides the sampling of the new chunk toward the current chunk after the latency and starts the new chunk at index $d$. ChunkResume\,+\,RTC shifts this guidance target by $\sigma$ control steps and starts the new chunk at index $d+\sigma$, where $\sigma$ is an estimate of the remaining regression (Appendix~\ref{app:variants}). It drops the $r_{\mathrm{plan}}$ test and switches at every query as RTC does, because the guidance pulls the new chunk toward the current chunk and the plan residual then no longer shows a plan change. Keeping the current chunk would then discard a chunk planned from a newer observation, whereas switching at index $d+\sigma$ keeps the task progress of the current chunk.

\textbf{Seeds and statistics.} Parameter selection and evaluation use separate seed sets. Development seeds (3000--3099) and confirmation seeds (3100--3199) together select the threshold $c$ (Appendix~\ref{app:gate}), and the confirmation seeds also serve the ablation (\cref{fig:abl}). No parameter is selected on the test seeds (2200--2249), which serve the method comparison (\cref{tab:full}), the asynchronous runs (\cref{tab:async}) and the threshold sensitivity (\cref{tab:thresh}). The restored-state experiments use their own seeds. Within each comparison, episodes are paired by seed. Since GPU inference is not exactly reproducible, repeated runs with one seed can differ in single episodes. Paired 95\% confidence intervals of the difference in successes use the Newcombe method~\cite{newcombe1998improved}.
 \subsection{Main Results in Simulation}
\label{sec:compare}

\begin{table*}[!t]
\centering
\caption{Comparison on the test seeds (2200--2249). Successes within the benchmark step limit out of 50 episodes per task. $\Sigma$: out of 250. Q/ep: policy queries per episode. Best per column in bold, second best underlined. $\Delta$: successes of ChunkResume minus those of the method on the same 250 episodes (95\% paired confidence interval). Short / mid / long horizon: $s{=}10$ / $s{=}30$ / $s{=}100$ for ACT (chunk 100), $s{=}15$ / $s{=}30$ / $s{=}50$ for \piofive{} (chunk 50). Prior methods use published or calibrated parameters (Appendix~\ref{app:baselines}). On ACT, ChunkTrust, AAC and TDHD are our adaptations. \na: not run on this policy (DVAC needs a denoising policy, and AutoHorizon reads decoder self-attention, which in this single-layer ACT does not depend on the observation and always gives $s{=}100$).}
\label{tab:full}
\footnotesize
\setlength{\tabcolsep}{2.45pt}
\newcommand{\dci}[3]{#1\,{\scriptsize(#2,\,#3)}}
\begin{adjustbox}{max width=\textwidth}
\begin{tabular}{l ccccc>{\columncolor{sumcol}}ccc<{\hspace{5pt}} ccccc>{\columncolor{sumcol}}ccc}
\toprule
 & \multicolumn{8}{c}{\textcolor{sosnavy}{\textbf{ACT}}} & \multicolumn{8}{c}{\textcolor{sosnavy}{\textbf{\boldmath\piofive}}} \\
\cmidrule(lr){2-9}\cmidrule(lr){10-17}
Method & \texttt{carry} & \texttt{gate} & \texttt{cube} & \texttt{hinge} & \texttt{spring} & $\Sigma$ & $\Delta$ & Q/ep & \texttt{carry} & \texttt{gate} & \texttt{cube} & \texttt{hinge} & \texttt{spring} & $\Sigma$ & $\Delta$ & Q/ep \\
\midrule
Short horizon & 27 & 0 & 1 & 5 & 10 & 43 & \dci{+36}{22}{50} & 75 & \secbest{23} & 0 & 1 & 9 & 4 & 37 & \dci{+18}{3}{33} & 50 \\
Mid horizon & 27 & 8 & \secbest{6} & 7 & 14 & \secbest{62} & \dci{+17}{4}{30} & 24 & 17 & 8 & \best{5} & 12 & 4 & 46 & \dci{+9}{$-$6}{24} & 25 \\
Long horizon & 13 & \secbest{9} & \best{8} & \best{9} & \secbest{15} & 54 & \dci{+25}{9}{40} & 8 & 13 & \best{11} & \secbest{4} & \secbest{13} & \best{6} & 47 & \dci{+8}{$-$7}{23} & 15 \\
\midrule
PACE~\cite{nie2026pace} & \secbest{28} & 4 & 4 & 5 & \secbest{15} & 56 & \dci{+23}{9}{37} & 48 & 22 & 0 & 1 & 11 & 4 & 38 & \dci{+17}{3}{31} & 52 \\
ChunkTrust~\cite{huang2026chunktrust} & 14 & 5 & \best{8} & \best{9} & 14 & 50 & \dci{+29}{13}{45} & 14 & 22 & \secbest{9} & 2 & 12 & 4 & \secbest{49} & \dci{+6}{$-$9}{21} & 24 \\
AAC~\cite{liang2026adaptive} & 25 & 2 & \secbest{6} & \secbest{8} & 10 & 51 & \dci{+28}{13}{42} & 29 & 16 & 0 & 0 & 4 & 0 & 20 & \dci{+35}{21}{49} & 79 \\
TDHD~\cite{su2026trajectory} & 27 & 0 & 4 & 6 & 13 & 50 & \dci{+29}{16}{42} & 33 & \best{25} & 0 & 0 & 6 & 0 & 31 & \dci{+24}{9}{39} & 84 \\
AutoHorizon~\cite{wang2026vla} & \na & \na & \na & \na & \na & \na & \na & \na & 22 & 1 & 1 & \secbest{13} & 3 & 40 & \dci{+15}{$-$1}{30} & 48 \\
DVAC~\cite{feng2026denoising} & \na & \na & \na & \na & \na & \na & \na & \na & 22 & 1 & 2 & 2 & 3 & 30 & \dci{+25}{11}{39} & 32 \\
\midrule
\rowcolor{sosrow}\textbf{ChunkResume (ours)} & \best{33} & \best{16} & \secbest{6} & 5 & \best{19} & \best{79} & \na & 67 & 19 & \best{11} & \best{5} & \best{15} & \secbest{5} & \best{55} & \na & 49 \\
\bottomrule
\end{tabular}
\end{adjustbox}
\end{table*}

ChunkResume achieves the highest total success on DuoBench with both policies (\cref{tab:full}). We compare it with fixed execution horizons and with six training-free adaptive execution methods in full episodes of the five tasks, with 50 episodes per task. The adaptive methods are PACE, ChunkTrust, AAC, TDHD, AutoHorizon and DVAC, and all of them choose the execution horizon at each query (\cref{sec:related}). On \piofive{}, every method follows its published implementation. On ACT, we run four of them. Three of these (ChunkTrust, AAC and TDHD) need a denoising process or repeated sampling, whereas ACT predicts one deterministic chunk, so we keep their signal and replace its source of variation. Appendix~\ref{app:baselines} describes each implementation and its calibration.

\textbf{Results on ACT.} ChunkResume outperforms all baselines on ACT. It succeeds in 79 of 250 episodes, whereas the best fixed horizon reaches 62 ($s{=}30$) and the best prior method reaches 56 (PACE). Against every method, the 95\% confidence interval of the paired difference lies above zero ($\Delta$ in \cref{tab:full}). The other methods trade one task for another, since short horizons do well on \texttt{carry\_pot} but fail on \texttt{transfer\_gate}, and long horizons do the opposite. In contrast, ChunkResume has the most successes on both tasks and on \texttt{spring\_door}. ChunkResume reaches this success while querying every 10 control steps as $s{=}10$ does (67 vs.\ 75 queries per episode, as more of its episodes end early). Since it keeps the current chunk while the plan stays the same, its executed actions were predicted on average 21 control steps earlier, between the 4.5 of $s{=}10$ and 50 of $s{=}100$.

\textbf{Results on \piofive{}.} ChunkResume also ranks first on \piofive{}. It succeeds in 55 of 250 episodes, against 49 for the best prior method (ChunkTrust) and 47 for the best fixed horizon ($s{=}50$). The paired interval lies above zero against $s{=}15$, PACE, AAC, DVAC and TDHD, and it includes zero against ChunkTrust, $s{=}50$, $s{=}30$ and AutoHorizon. The short horizon $s{=}15$ queries as often as ChunkResume (50 vs.\ 49 queries per episode), yet it succeeds in only 37 episodes and in no \texttt{transfer\_gate} episode. The margin of ChunkResume over the other methods is smaller than on ACT, and \cref{sec:sens} shows that resuming and the $r_{\mathrm{plan}}$ test both add fewer successes on \piofive{} than on ACT.
 \subsection{Main Results on a Real Robot}
\label{sec:real}

ChunkResume also makes a real arm faster. Combined with RTC, it finishes a task with stationary objects and a task with moving objects about two seconds sooner than RTC alone (\cref{tab:real}).

\begin{figure}[t]
\centering
\includegraphics[width=\figcol]{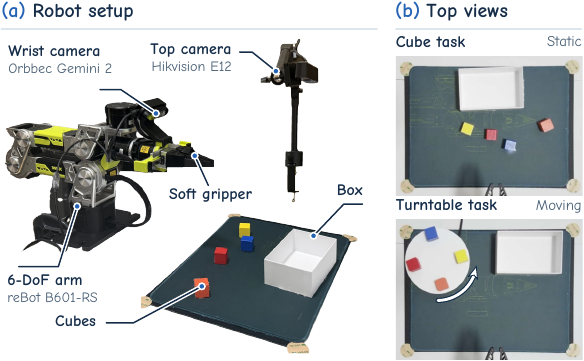}
\caption{Real-robot setup. (a)~A 6-DoF arm with a soft parallel gripper, shown in the cube task. The top camera is drawn closer to the arm than it is mounted. (b)~Top-camera images of the two tasks. In the turntable task, the cubes turn counterclockwise with the turntable (arrow). \piofive{} receives the images of the top camera and the wrist camera.}
\label{fig:realsetup}
\end{figure}

\textbf{Setup.} The arm is a 6-DoF reBot B601-RS with a soft parallel gripper and runs joint-position control at 30\,Hz (\cref{fig:realsetup}). In the cube task, the arm places four cubes into a box. In the turntable task, the four cubes lie on a turntable that turns once in about 28\,s, so the arm has to grasp moving cubes. We fine-tuned \piofive{} on 50 teleoperated demonstrations of the cube task and continued from this checkpoint on 46 teleoperated demonstrations of the turntable task. The policy runs asynchronously on a laptop, where inference takes about 180\,ms, i.e., between five and six control steps. We compare RTC with ChunkResume\,+\,RTC. Both conditions query every 15 control steps and use RTC with the same guidance, and ChunkResume\,+\,RTC additionally shifts the guidance target and the resume index by $\sigma$ control steps (\cref{sec:setup}). On the real arm, $\sigma$ is estimated from the regressions measured at earlier switches, so that the sampler stays unchanged (Appendix~\ref{app:variants}). Since ChunkResume\,+\,RTC switches at every query and runs without the $r_{\mathrm{track}}$ test here, this experiment tests only resuming. Within each task, both conditions use the same checkpoint and the same gripper logic, and we run 30 trials per condition and task in cyclic ABBA order (A: RTC, B: ChunkResume\,+\,RTC).

\begin{table}[t]
\centering
\caption{Real-robot results with \piofive{}, 30 trials per condition and task in cyclic ABBA order. Ours: ChunkResume. A trial succeeds when all four cubes end up in the box. Last release: mean time of the last release in successful trials. Behind: mean control steps by which the new chunk is behind the current chunk at the switch and 12 actions after the switch.}
\label{tab:real}
\footnotesize
\setlength{\tabcolsep}{5pt}
\begin{tabular}{ll cccc}
\toprule
Task & Method & Success & Last release (s) & Behind at switch & Behind after 12 actions \\
\midrule
Cube & RTC & 18/30 & 28.0 & 0.4 & 1.6 \\
\rowcolor{sosrow} & \textbf{Ours\,+\,RTC} & \best{24/30} & \best{25.9} & \best{0.0} & \best{0.4} \\
\midrule
Turntable & RTC & 25/30 & 25.0 & 0.4 & 1.6 \\
\rowcolor{sosrow} & \textbf{Ours\,+\,RTC} & \best{26/30} & \best{23.3} & \best{0.0} & \best{0.5} \\
\bottomrule
\end{tabular}
\end{table}

\textbf{Task completion time.} ChunkResume\,+\,RTC completes both tasks sooner than RTC. Among successful trials, ChunkResume\,+\,RTC releases the last cube 2.1\,s sooner than RTC in the cube task and 1.7\,s sooner in the turntable task (Mann-Whitney U test, $p<0.001$ in both tasks, \cref{tab:real}). In both tasks, ChunkResume\,+\,RTC also finishes earlier on average than the teleoperated demonstrations (27.1\,s and 24.2\,s), whereas RTC finishes later. The success rates do not differ significantly, with 24 against 18 successful trials in the cube task and 26 against 25 in the turntable task (Fisher exact test, $p=0.16$ and $p=1.0$).

\begin{figure*}[t]
\centering
\includegraphics[width=\textwidth]{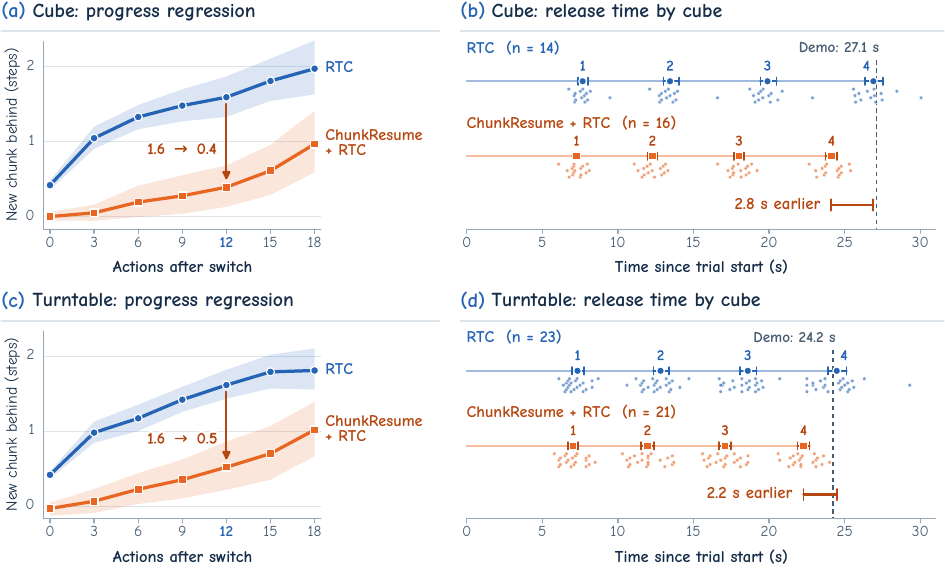}
\caption{Real-robot results in the cube task (top) and the turntable task (bottom). (a,\,c)~Control steps by which the new chunk is behind the current chunk, measured over windows that start a given number of actions after the switch to the new chunk. Lines show the mean over 30 trials per condition and bands a 95\% bootstrap confidence interval. Arrows mark the reduction after 12 actions. (b,\,d)~Mean release time of each cube in successful trials without a regrasp, with a 95\% bootstrap confidence interval and single trials as dots. The dashed line marks the mean release time of the last cube in the teleoperated demonstrations.}
\label{fig:realabba}
\end{figure*}

\textbf{Regression reduction.} Progress regression also occurs on the real arm, and ChunkResume\,+\,RTC reduces it in both tasks. During the trials, the observed state lags behind the commanded state by two to four control steps, depending on the joint. For each switch, we align the new chunk with the current chunk over windows that start a given number of actions after the switch (\cref{fig:realabba}a and c). With RTC alone, the new chunk is 0.4 control steps behind at the switch and 1.6 control steps behind after 12 actions in both tasks, so the regression grows once the guidance no longer holds the new chunk on the current chunk. With ChunkResume\,+\,RTC, the new chunk is 0.0 control steps behind at the switch and 0.4 and 0.5 control steps behind after 12 actions in the cube and turntable tasks (Mann-Whitney U test on the means of the 30 trials per condition, $p<10^{-5}$ after 12 actions in both tasks). Progress regression and its reduction are similar for moving and stationary cubes.

\textbf{Time saved per cube.} The time saved by ChunkResume\,+\,RTC grows with every cube. Since regrasps add random delays to the total completion time, \cref{fig:realabba}b and d use only the trials in which the gripper closes exactly once on each cube (14 trials with RTC and 16 with ChunkResume\,+\,RTC in the cube task, and 23 and 21 in the turntable task). Both conditions start identically and open the gripper after about 3\,s in the cube task and 2.5\,s in the turntable task. Each cube after the first then takes 0.6 to 0.9\,s less with ChunkResume\,+\,RTC. As a result, ChunkResume\,+\,RTC is 0.4\,s ahead at the first cube and 2.8\,s ahead at the last cube in the cube task (95\% bootstrap confidence interval 2.1 to 3.6\,s), and 0.3\,s and 2.2\,s ahead in the turntable task (1.5 to 2.9\,s).
 \subsection{Cross-Benchmark Generalization}
\label{sec:aloha}

The gain of ChunkResume generalizes to a second benchmark and a third policy. We compare restarting with ChunkResume on the ALOHA simulation benchmark~\cite{zhao2023learning} with the checkpoints released for it and no further training. ACT uses the original checkpoints for Transfer Cube and Insertion with a chunk of 100 actions, and \pizero{}~\cite{black2024vision} uses the checkpoint that its authors released for Transfer Cube with a chunk of 50 actions. An episode succeeds when it reaches the final reward within 400 control steps, and every condition runs the same 200 seeds. Both strategies run at the same execution horizon $s$, with executing the whole chunk as the reference. ChunkResume keeps the search range and both thresholds of the main experiments, and only $u$ is measured again for each policy (Appendix~\ref{app:aloha}). Since ChunkResume needs a chunk longer than $s$, the comparison covers horizons from $s{=}5$ to half the prediction horizon, i.e., up to $s{=}50$ for ACT and $s{=}25$ for \pizero{}.

\begin{table}[t]
\centering
\caption{Restarting and ChunkResume at the same execution horizon $s$ on ALOHA. Successes within 400 control steps out of 200 episodes. $\Delta$: successes of ChunkResume minus those of restarting on the same seeds, with the 95\% paired confidence interval. Each group header gives the successes when the whole chunk is executed.}
\label{tab:aloha}
\footnotesize
\setlength{\tabcolsep}{6pt}
\newcommand{\dci}[3]{#1\,{\scriptsize(#2,\,#3)}}
\newcommand{\grp}[1]{\multicolumn{4}{@{}l}{\textcolor{sosnavy}{\textbf{#1}}}}
\begin{tabular}{@{}c cc c@{}}
\toprule
$s$ & Restart & ChunkResume & $\Delta$ \\
\midrule
\grp{ACT, Transfer Cube (whole chunk $s{=}100$: 160)} \\
50 & 141 & 159 & \dci{+18}{5}{31} \\
20 & 126 & 155 & \dci{+29}{13}{44} \\
10 & 9 & 156 & \dci{+147}{133}{158} \\
5 & 3 & 151 & \dci{+148}{134}{159} \\
\midrule
\grp{ACT, Insertion (whole chunk $s{=}100$: 36)} \\
50 & 47 & 41 & \dci{$-$6}{$-$18}{6} \\
20 & 18 & 32 & \dci{+14}{4}{25} \\
10 & 0 & 29 & \dci{+29}{20}{40} \\
5 & 0 & 17 & \dci{+17}{10}{26} \\
\midrule
\grp{\pizero{}, Transfer Cube (whole chunk $s{=}50$: 152)} \\
25 & 142 & 147 & \dci{+5}{$-$9}{19} \\
10 & 115 & 143 & \dci{+28}{13}{43} \\
5 & 93 & 134 & \dci{+41}{24}{57} \\
\bottomrule
\end{tabular}
\end{table}

\textbf{Effect of restarting.} Restarting succeeds less often as the execution horizon shrinks. On Transfer Cube, ACT succeeds in 160 of 200 episodes with the whole chunk but in only 9 when it restarts every 10 control steps (\cref{tab:aloha}), and \pizero{} succeeds in 152 and 115 episodes. The example released with the \pizero{} checkpoint executes 10 actions per chunk, so the success already drops in the setting that the authors provide. On Insertion, ACT fails in every episode when it restarts every 10 or 5 control steps, against 36 successes with the whole chunk.

\textbf{Effect of ChunkResume.} ChunkResume recovers most of the lost success. At every $s$ of 20 control steps or less, ChunkResume succeeds more often than restarting, and the paired 95\% confidence interval lies above zero. The gain is smallest at the largest $s$, where restarting switches least often, and the paired interval includes zero only on Insertion at $s{=}50$ ($-6$ successes) and on \pizero{} at $s{=}25$ ($+5$). On ACT Transfer Cube, ChunkResume succeeds in 151 to 159 episodes at every $s$, against 160 for the whole chunk, and each paired interval against the whole chunk includes zero. Where both succeed, ChunkResume also completes Transfer Cube a median of 6.5 to 11 control steps sooner than the whole chunk with both policies. At $s{=}5$, ChunkResume does not recover all lost successes, since it has 18 fewer successes than the whole chunk on \pizero{} and 19 fewer on Insertion.

\textbf{Regression across policies.} The size of the regression explains why restarting hurts ACT more than \pizero{}. At the queries of ChunkResume with $s{=}10$, the new ACT chunk starts behind the current chunk in 70\% of cases, by a median of 5 control steps, whereas for \pizero{} these values are 54\% and 2 control steps. ACT has the larger regression and also loses more successes when it restarts every 10 control steps (151 against 37 relative to the whole chunk), as progress regression predicts.
 \subsection{Asynchronous Inference}
\label{sec:async}

\begin{table}[t]
\centering
\caption{Asynchronous inference (test seeds 2200--2249). Successes within the step limit out of 50 per task. $d$: inference latency in control steps. Ours: ChunkResume. +\,comp.: with latency compensation. Best per column within each policy in bold, second best underlined. $\Delta$: difference in successes on the same 250 episodes (95\% paired confidence interval), ChunkResume minus the method on ACT as in \cref{tab:full}, and the method minus RTC on \piofive{}. $\Delta T$: median difference in completion time (control steps) in the same order on episodes where both succeed (negative is faster).}
\label{tab:async}
\footnotesize
\setlength{\tabcolsep}{1.2pt}
\renewcommand{\arraystretch}{0.94}
\newcommand{\dcia}[3]{#1\,{\scriptsize(#2,\,#3)}}
\begin{tabular}{l ccccc>{\columncolor{sumcol}}ccc}
\toprule
Method & \texttt{carry} & \texttt{gate} & \texttt{cube} & \texttt{hinge} & \texttt{spring} & $\Sigma$ & $\Delta$ & $\Delta T$ \\
\midrule
\multicolumn{9}{l}{\textcolor{sosnavy}{\textbf{ACT}, $d=3$}} \\
$s{=}10$\,+\,comp. & 27 & 1 & 0 & 6 & 5 & 39 & \dcia{+40}{27}{54} & $-$28 \\
$s{=}30$\,+\,comp. & 26 & 5 & 7 & 5 & \secbest{14} & 57 & \dcia{+22}{7}{37} & $-$5 \\
$s{=}97$\,+\,comp. & 14 & \secbest{13} & \best{9} & \best{10} & \secbest{14} & 60 & \dcia{+19}{4}{34} & $-$5 \\
\rowcolor{sosrow}\textbf{Ours} & \best{38} & \best{14} & 7 & 6 & \secbest{14} & \best{79} & \na & \na \\
\midrule
\multicolumn{9}{l}{\textcolor{sosnavy}{\textbf{ACT}, $d=6$}} \\
$s{=}10$\,+\,comp. & 28 & 1 & 0 & \secbest{7} & 10 & 46 & \dcia{+30}{16}{44} & $-$16 \\
$s{=}30$\,+\,comp. & 23 & 9 & \secbest{8} & 4 & \secbest{14} & 58 & \dcia{+18}{3}{33} & +4 \\
$s{=}94$\,+\,comp. & 14 & 8 & \secbest{8} & \best{10} & \best{15} & 55 & \dcia{+21}{6}{36} & +4 \\
\rowcolor{sosrow}\textbf{Ours} & \secbest{36} & 12 & \secbest{8} & 6 & \secbest{14} & \secbest{76} & \na & \na \\
\midrule
\multicolumn{9}{l}{\textcolor{sosnavy}{\textbf{\boldmath\piofive}, $d=3$}} \\
$s{=}15$\,+\,comp. & \secbest{23} & 1 & 2 & \best{15} & 5 & 46 & \dcia{$-$19}{$-$34}{$-$4} & +24 \\
RTC & \secbest{23} & 10 & 6 & 12 & \best{14} & 65 & \na & \na \\
\rowcolor{sosrow}\textbf{Ours} & 17 & 10 & 3 & \secbest{13} & 5 & 48 & \dcia{$-$17}{$-$33}{$-$1} & $-$24 \\
\rowcolor{sosrow}\textbf{Ours\,+\,RTC} & 20 & \best{18} & 7 & \secbest{13} & 8 & \secbest{66} & \dcia{+1}{$-$13}{15} & $-$19 \\
\midrule
\multicolumn{9}{l}{\textcolor{sosnavy}{\textbf{\boldmath\piofive}, $d=6$}} \\
$s{=}15$\,+\,comp. & 21 & 2 & 3 & \best{15} & 3 & 44 & \dcia{$-$17}{$-$32}{$-$2} & +28 \\
RTC & 19 & 10 & \secbest{9} & \secbest{13} & \secbest{10} & 61 & \na & \na \\
\rowcolor{sosrow}\textbf{Ours} & \best{24} & \secbest{15} & 8 & \best{15} & 2 & 64 & \dcia{+3}{$-$13}{19} & $-$15 \\
\rowcolor{sosrow}\textbf{Ours\,+\,RTC} & 20 & \best{18} & \best{10} & \secbest{13} & 9 & \best{70} & \dcia{+9}{$-$6}{24} & $-$13 \\
\bottomrule
\end{tabular}
\end{table}

ChunkResume keeps its gain when inference takes time. The simulations in \cref{sec:compare,sec:aloha} use synchronous execution, where inference takes zero control steps and the regression arises from the tracking lag alone. On a practical system, inference takes $d > 0$ control steps while the robot keeps executing the current chunk, so the inference latency $d$ adds to the regression. Proposition~\ref{prop:regress} predicts that latency compensation removes this part $d$ but not the part $\ell$ that arises from the tracking lag. We emulate a fixed inference latency of $d$ control steps, so that a chunk queried at control step $t$ becomes available at control step $t+d$. Latency compensation starts this chunk at index $d$, since $d$ actions are executed during inference~\cite{black2025real}. We apply latency compensation to $s{=}10$, $s{=}30$ and the long horizon $s{=}100{-}d$, which is shorter than 100 because the current chunk must cover the latency. ChunkResume decides once the policy returns the new chunk (requiring $H \ge \K + J + d$) and searches shifts up to $J+d$. The executed actions then add to $\hat\delta$, so ChunkResume needs no separate latency compensation. The other settings and the test seeds are those of \cref{tab:full}.

On \piofive{}, we also run ChunkResume\,+\,RTC (\cref{sec:setup}). In simulation, it sets $\sigma$ to the $\hat\delta$ of the first denoising estimate without a load and to $\min(\hat\delta,\hat\lambda+1)$ under a load, so it keeps resuming and the limit $\hat\lambda+1$ after a tracking loss and needs no extra inference.

\textbf{ACT under latency.} ChunkResume keeps its success rate on ACT under latency. It succeeds in 79 of 250 episodes at $d=3$ and in 76 at $d=6$ (\cref{tab:async}), against 79 without latency (\cref{tab:full}). In contrast, $s{=}10$ with latency compensation succeeds in 39 and 46 episodes, 40 and 30 fewer than ChunkResume. Like $s{=}10$ without latency, it fails almost every \texttt{transfer\_gate} and \texttt{transfer\_cube} episode, and where both succeed, it needs a median of 28 more control steps at $d=3$ and 16 more at $d=6$. The horizons $s{=}30$ and $s{=}100{-}d$ with latency compensation succeed in 55 to 60 episodes, 18 to 22 fewer than ChunkResume, and every paired interval lies above zero. Where both succeed, ChunkResume is 5 control steps faster at $d=3$ and 4 control steps slower at $d=6$. The median estimated chunk lag $\hat\delta$ of ChunkResume is 6 and 8, so ChunkResume starts the new chunk two to three control steps beyond the latency, which is close to the tracking lag. Latency compensation therefore removes the effect of the latency but not the progress regression that arises from the tracking lag.

\textbf{Resume index at fixed switch times.} Isolating the resume index under latency shows that chunk alignment significantly outperforms latency compensation alone. On the three shared-object tasks at $\K=10$ and $d=3$ (150 episodes), disabling both switching tests so that every variant switches to every new chunk gives 40 successes for chunk alignment against 28 for latency compensation (paired 95\% CI $+2.1$ to $+14.0$ percentage points, Appendix~\ref{app:fixed}, \cref{tab:async_entry}). On the same schedule, a fixed index of $d+4=7$ succeeds in 38 episodes and matching the measured arm motion during inference to a prefix of the new chunk succeeds in 33; neither difference from chunk alignment is conclusive. On \texttt{transfer\_gate}, chunk alignment completes 11 episodes within the step limit that measured prefix matching misses, and 9 of those 11 succeed under measured prefix matching when given 300 extra steps.

\textbf{\piofive{} under latency.} On \piofive{}, the success rate of ChunkResume\,+\,RTC does not differ significantly from that of RTC at either latency, and ChunkResume\,+\,RTC completes the task sooner where both succeed. At $d=3$, ChunkResume\,+\,RTC succeeds in 66 of 250 episodes against 65 for RTC, and the paired interval includes zero. Where both succeed, it needs a median of 19 fewer control steps. A repetition on 500 new episodes per method (seeds 2500--2599) gives the same result. ChunkResume\,+\,RTC succeeds in 116 against 125 for RTC, the paired interval from $-29$ to 11 successes includes zero, and it again needs 16 fewer control steps. At $d=6$, ChunkResume\,+\,RTC succeeds in 70 episodes against 61 for RTC, the paired interval also includes zero, and it needs 13 fewer control steps. The combination matters at the shorter latency. ChunkResume without RTC succeeds in 64 episodes at $d=6$ but only in 48 at $d=3$, close to the 46 of $s{=}15$ with latency compensation.

 \subsection{Ablation and Threshold Sensitivity}
\label{sec:sens}

\begin{figure}[t]
\centering
\includegraphics[width=\figcol]{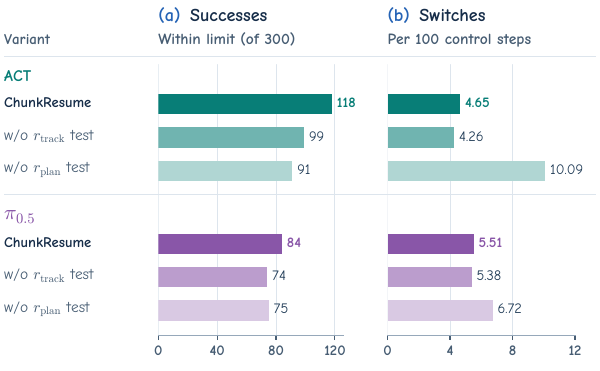}
\caption{Ablation on confirmation seeds 3100--3199 (three tasks, 300 episodes per policy and variant). Each variant removes one component of ChunkResume and keeps everything else as in \cref{tab:full}. (a)~Successes within the benchmark step limit. (b)~Chunk switches per 100 control steps.}
\label{fig:abl}
\end{figure}

Resuming contributes the most to the success of ChunkResume, and both tests add to it. We first add the components to the short horizon one by one, then remove single tests from ChunkResume, and then replace chunk alignment by a fixed index. These comparisons use the confirmation seeds with 300 episodes per policy and variant. Finally, we vary the two thresholds.

\textbf{Contribution of resuming.} Resuming provides the largest share of the gain over restarting. We compare four variants that all query every $s$ control steps. The first variant restarts at every query, as the short horizon does. The second variant switches at the same times but resumes the new chunk, i.e., skips the previously commanded actions. It succeeds in 90 of 300 episodes on ACT against 42 for restarting (paired 95\% confidence interval of the difference 34 to 62) and in 68 against 51 on \piofive{} (2 to 32). On \piofive{}, this gain arises from \texttt{transfer\_gate} and \texttt{transfer\_cube}, whereas restarting does better on \texttt{carry\_pot}. The third variant adds the $r_{\mathrm{track}}$ test. Since this variant already switches at every query, the $r_{\mathrm{track}}$ test only limits the resume index under a load and adds 4 successes on ACT and 6 on \piofive{}. The fourth variant also keeps the current chunk without a plan change (the $r_{\mathrm{plan}}$ test), which gives ChunkResume. It adds 21 successes on ACT and 9 on \piofive{}, and only the interval on ACT lies above zero. Of the 73 additional successes of ChunkResume over restarting on ACT, resuming thus provides 48, and of the 32 additional successes on \piofive{} it provides 17.

\textbf{Contribution of the two tests.} The $r_{\mathrm{plan}}$ and $r_{\mathrm{track}}$ tests each raise the success on ACT, whereas on \piofive{} only the $r_{\mathrm{track}}$ test has a clear effect. \Cref{fig:abl}a removes one test at a time from ChunkResume in separate runs on the same confirmation seeds. On ACT, the success drops from 118 to 91 of 300 episodes without the $r_{\mathrm{plan}}$ test and to 99 without the $r_{\mathrm{track}}$ test, since ChunkResume then keeps the current chunk under a load. Both paired intervals lie above zero. In contrast, the success on \piofive{} drops only from 84 to 75 and 74, and only the second interval lies above zero. The $r_{\mathrm{plan}}$ test has a smaller effect on \piofive{}, since it removes 54\% of the switches on ACT but only 18\% on \piofive{} (\cref{fig:abl}b). The reason is that \piofive{} samples its chunks, so they differ between queries even when the plan of the policy stays the same.

\textbf{Fixed resume index.} Chunk alignment also outperforms a fixed resume index, in speed from restored states and in success in full episodes. From restored states (\cref{sec:setup}), skipping a fixed 3 or 4 actions closes 71\% and 87\% of the placement gap, against 97\% for chunk alignment without the two tests, and falls further behind chunk alignment as the tracking lag grows (\cref{fig:gain}b, Appendix~\ref{app:fixed}). In full episodes, we replace chunk alignment by a fixed resume index and keep both switching tests. On the development seeds, we try indices 3, 4 and 5 and keep the one with the most successes, which is 4 on ACT and 5 on \piofive{}. At the default gains on the confirmation seeds, ChunkResume has 14 more successes than the fixed index on ACT (paired 95\% confidence interval 1 to 27) and 20 more on \piofive{} (4 to 36). We then change the tracking lag by halving or doubling the stiffness $k_p$, or by halving it at control step 150. Over these three settings and both policies, only ChunkResume succeeds in 193 paired episodes and only the fixed index in 141 (one-sided exact McNemar test, $p = 0.003$). Although the fixed index finishes earlier where both succeed (Appendix~\ref{app:fixed}), chunk alignment raises the success rate at the default gains and when the lag changes during or between episodes, as it measures the regression per query.

\begin{table}[t]
\centering
\caption{Threshold sensitivity on test seeds 2200--2249 (successes within the limit, 50 per task). Defaults: $\epsilon{=}0.07$\,rad, $c{=}6$.}
\label{tab:thresh}
\footnotesize
\setlength{\tabcolsep}{2.6pt}
\resizebox{\figcol}{!}{%
\begin{tabular}{lccc>{\columncolor{sumcol}}cccc>{\columncolor{sumcol}}c}
\toprule
 & \multicolumn{4}{c}{\textcolor{sosnavy}{\textbf{ACT}}} & \multicolumn{4}{c}{\textcolor{sosnavy}{\textbf{\boldmath\piofive{}}}} \\
\cmidrule(lr){2-5}\cmidrule(lr){6-9}
Variant & carry & gate & cube & $\Sigma$ & carry & gate & cube & $\Sigma$ \\
\midrule
$\epsilon{=}0.05$ & 31 & 22 & 4 & 57 & 22 & 11 & 4 & 37 \\
$\epsilon{=}0.10$ & 32 & 13 & 7 & 52 & 16 & 12 & 5 & 33 \\
$c{=}3$ & 26 & 17 & 3 & 46 & 23 & 10 & 4 & 37 \\
$c{=}12$ & 35 & 20 & 7 & 62 & 14 & 10 & 6 & 30 \\
\midrule
\rowcolor{sosrow}ChunkResume (default) & 33 & 16 & 6 & 55 & 19 & 11 & 5 & 35 \\  %
\bottomrule
\end{tabular}}
\end{table}

\textbf{Threshold sensitivity.} ChunkResume is insensitive to the tracking threshold $\epsilon$, whereas the plan threshold $c$ balances the two policies. \Cref{tab:thresh} changes one threshold at a time on the test seeds. Setting $\epsilon$ to 0.05 or 0.10\,rad changes the total of each policy by at most 3 of 150 episodes. The threshold $c$ decides how large the difference between two chunks must be before ChunkResume switches early. A larger $c$ keeps the current chunk longer. On ACT, the successes rise from 46 at $c=3$ to 62 at $c=12$, while on \piofive{} they fall from 37 to 30. The default $c=6$ lies between these values on both policies (55 and 35). It was selected on the development and confirmation seeds before these runs (\cref{fig:gatesens} in Appendix~\ref{app:gate}).
 \subsection{Speed and Responsiveness}
\label{sec:analysis}

ChunkResume combines the speed of a long execution horizon with most of the responsiveness of a short one. This section measures both properties from identical restored states with ACT, so that all conditions differ only in how they execute the chunks.

\subsubsection{Speed Recovery}
\label{sec:sosms}

Skipping the previously commanded actions recovers most of the time that restarting loses. On restored states, we compare $s{=}10$, $s{=}100$ and ChunkResume, which queries the policy every 10 control steps. If ChunkResume avoids progress regression while keeping frequent replanning, it should approach the speed of $s{=}100$ while keeping at least the success rate of $s{=}10$. We evaluate this expectation first overall and then isolate the role of resuming against the $r_{\mathrm{plan}}$ and $r_{\mathrm{track}}$ tests.

\textbf{Speed and pass rate.} ChunkResume is almost as fast as the long horizon and passes more points than the short horizon. In placement (62 points), ChunkResume closes 90\% of the completion-time gap between $s{=}10$ and $s{=}100$. Within the original step limit, this faster execution raises the number of passed points from 10 for $s{=}10$ to 29 for ChunkResume, against 37 for $s{=}100$, while almost every point passes with the extended limit (59 for ChunkResume and $s{=}100$, 56 for $s{=}10$). In co-lifting (199 points), ChunkResume closes 98\% of the time gap and passes 137 points with the extended limit, against 118 for $s{=}10$ and 106 for $s{=}100$.

\textbf{Role of resuming.} Resuming, i.e., skipping the previously commanded actions, drives the speed of ChunkResume. Since ChunkResume switches only 37\% as often as $s{=}10$, its speed could also come from switching less often (the $r_{\mathrm{plan}}$ test). To separate these two effects, we remove both tests so that ChunkResume switches at every query and only resumes the new chunk. This variant still closes 97\% of the placement gap. Command trajectories after a switch show the same effect. Over the five control steps after a switch, the commanded state advances by 3.27 steps of the plan with ChunkResume, against about 5 without regression, whereas it moves back by 0.88 steps with $s{=}10$, losing about 5.9 steps of the plan at every switch.

\begin{figure}[t]
\centering
\includegraphics[width=\figcol]{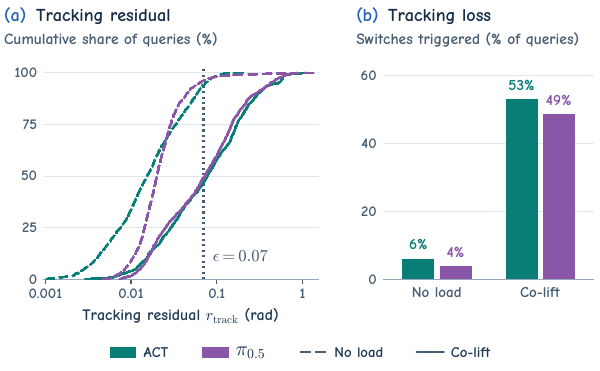}
\caption{The residual $r_{\mathrm{track}}$ separates movement with and without a load (ChunkResume, test seeds 2200--2249). (a)~Distribution of $r_{\mathrm{track}}$ at query times without a load (\texttt{transfer\_gate}, dashed) and while co-lifting (\texttt{carry\_pot} after the grasp, solid). Dotted line: threshold $\epsilon$. The median residual is 0.015\,rad (ACT) and 0.020\,rad (\piofive{}) without a load, against 0.078 and 0.074\,rad in co-lifting. (b)~Share of queries with $r_{\mathrm{track}}>\epsilon$, which is 53\% (ACT) and 49\% (\piofive{}) of co-lifting queries, against 6\% and 4\% without a load.}
\label{fig:stall}
\end{figure}

\textbf{Role of the two tests.} The $r_{\mathrm{plan}}$ and $r_{\mathrm{track}}$ tests leave the speed almost unchanged and protect the success under a load. Without the $r_{\mathrm{plan}}$ test, ChunkResume still closes 90\% and 102\% of the gap in the two phases, and without the $r_{\mathrm{track}}$ test it closes 94\% and 105\%. Their benefit appears instead in co-lifting, the phase in which frequent replanning helps (\cref{sec:obs}). Without the $r_{\mathrm{plan}}$ test, passed co-lifting points drop from 137 to 125, and without the $r_{\mathrm{track}}$ test to 114, near the 118 of $s{=}10$. The $r_{\mathrm{track}}$ test responds to this load, since $r_{\mathrm{track}}$ exceeds $\epsilon$ at about half of the co-lifting queries in full episodes, against at most 6\% without a load (\cref{fig:stall}).
 \subsubsection{Responsiveness to Scene Changes}
\label{sec:perturb}
ChunkResume reacts to a scene change much sooner than a long horizon, although it keeps the current chunk while the plan stays the same. Since ChunkResume switches only 37\% as often as $s{=}10$ (\cref{sec:sosms}), it executes actions predicted from older observations than a short horizon does. To measure the reaction, we return to the 62 ACT placement points of \cref{sec:sosms} and move the placement mat by 14 or 20\,cm along the table. The mat moves five control steps after each point, before any method has observed the change. We run each method from the same state with and without the move. The reaction time is the number of control steps until the executed action differs from that of the run without the move by more than 0.05\,rad in any joint.

\begin{figure}[t]
\centering
\includegraphics[width=\figcol]{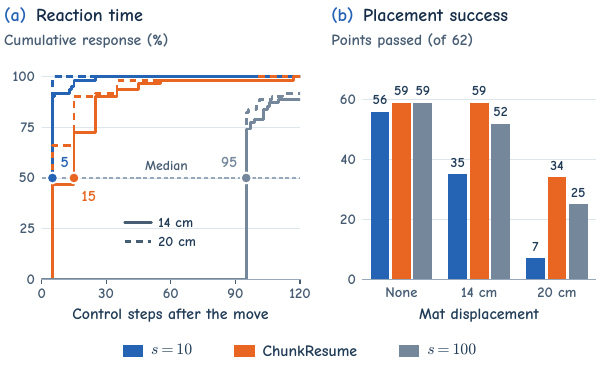}
\caption{The placement mat is moved by 14 or 20\,cm five control steps after the restored state (62 placement points, ACT). (a)~Share of points at which the executed action differs from that of the same method without the move within a given number of control steps after the move (solid: 14\,cm, dashed: 20\,cm, dots: median for 14\,cm). (b)~Points passed within the extended step limit by each method, without and with the move.}
\label{fig:perturb}
\end{figure}

\textbf{Reaction time.} ChunkResume reacts within one or two queries. The horizon $s{=}10$ reacts at its next query (median 5 control steps), whereas $s{=}100$ reacts only at the query after 100 control steps (median 95, \cref{fig:perturb}a). ChunkResume reacts after a median of 15 control steps for the 14\,cm move and 5 control steps for the 20\,cm move, with 73\% and 90\% of the points within 20 control steps. At the first query after the move, ChunkResume switches at 47\% and 65\% of the points, against 16\% without the move, since the $r_{\mathrm{plan}}$ test detects the new plan.

\textbf{Placement after the move.} After the move, ChunkResume completes the placement more often than both fixed horizons. With the 14\,cm move, ChunkResume passes 59 of 62 points within the extended limit, as many as without the move, whereas $s{=}10$ drops from 56 to 35 and $s{=}100$ from 59 to 52 (\cref{fig:perturb}b). The 20\,cm move lowers the success of all three methods, and ChunkResume passes 34 points, against 25 for $s{=}100$ and 7 for $s{=}10$. The two fixed horizons fail for different reasons. The short horizon observes the move at once but mostly does not finish lowering the object, whereas the long horizon releases the object at its original position, which can then lie next to the moved placement mat.
 \subsection{Insights into Short Execution Horizons}
\label{sec:insight}

The main results show that short execution horizons fail more often when they restart every chunk. This section explains the reason. Short horizons lose mainly time, and this time is lost to progress regression, which follows the tracking lag of the arm.

\subsubsection{Slowdown of Short Execution Horizons}
\label{sec:obs}

Short execution horizons fail mainly because they are slower, as in the episode of \cref{fig:teaser}a. If this is the main reason, extending the step limit should remove most of their gap in success to long horizons. We test this from restored states on separate seeds. In placement (139 points), replanning every 20 control steps passes 39 points within the original step limit, against 78 for $\K{=}100$. With the extended limit, the counts become 131 and 134, so 92\% of the gap disappears. In addition, $s{=}20$ is slower at 124 of the 131 points where both horizons pass, by a median of 22 control steps. In co-lifting, where both arms carry the pot, the short horizon $s{=}10$ passes more points than $s{=}100$ with both limits, so frequent replanning helps here. Even so, it is slower (median 72 vs.\ 59 control steps). In both phases, the short horizon thus needs more control steps to finish.

\begin{figure}[t]
\centering
\includegraphics[width=\figcol]{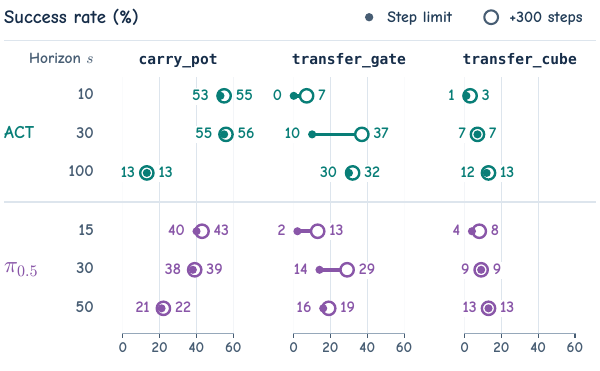}
\caption{Extra time helps shorter horizons more than the longest one and changes the ranking of the horizons on \texttt{transfer\_gate}. Success rate within the step limit (filled) and with 300 extra control steps (hollow). Full episodes with ACT and \piofive{}, 100 per task and horizon, seeds 1400--1499.}
\label{fig:obs}
\end{figure}

Full episodes of both policies show the same effect of extra time (\cref{fig:obs}). With 300 extra control steps, shorter horizons gain more successes than the longest one. On \texttt{transfer\_gate}, extra time even changes the ranking of the horizons for both ACT (37 successes for $s{=}30$ against 32 for $s{=}100$) and \piofive{} (29 for $s{=}30$ against 19 for $s{=}50$). Short horizons therefore lose mainly time.

 \subsubsection{Mechanism of Progress Regression}
\label{sec:mechexp}

\Cref{sec:obs} shows that short execution horizons lose mainly time. To trace where this time goes, we test three links of the mechanism in order: whether the smooth bound of \cref{cor:cost} predicts the slowdown, whether the predicted regression appears directly in the commands and arm trajectory, and whether changing the tracking lag changes the regression. We then test whether removing the lag from the state input of the policy eliminates the regression without any change to execution.

\textbf{Completion-time prediction.} The smooth bound $\tilde N = T\,\K/(\K - \delta_{\mathrm{eff}})$, which follows from \cref{cor:cost} (\cref{eq:cost} in Appendix~\ref{app:proofs}), accurately predicts the mean completion times of unseen execution horizons. This approximation depends only on a single continuous effective regression $\delta_{\mathrm{eff}}$ and the phase length $T$ of each point. We therefore fit $\delta_{\mathrm{eff}}$ on two horizons with $T$ free per point (Appendix~\ref{app:cost}) and predict unseen horizons out of sample. On the 131 placement points of \cref{sec:obs} that pass with both $s{=}20$ and $s{=}100$, the fit gives $\delta_{\mathrm{eff}} = 4.36$ control steps per switch (95\% CI 3.89--4.86). With this $\delta_{\mathrm{eff}}$, the horizon $s{=}30$ should be 14.7 control steps slower than $s{=}100$ on average, and the measured difference is also 14.7. Similarly, on the 121 points that pass with all four horizons, the same procedure predicts a mean of 208.0 control steps for $s{=}10$, against 208.2 measured (\cref{fig:cost}a in Appendix~\ref{app:cost}). \Cref{tab:cost} in the same appendix lists the fits for all settings.

\begin{figure}[t]
\centering
\includegraphics[width=\figcol]{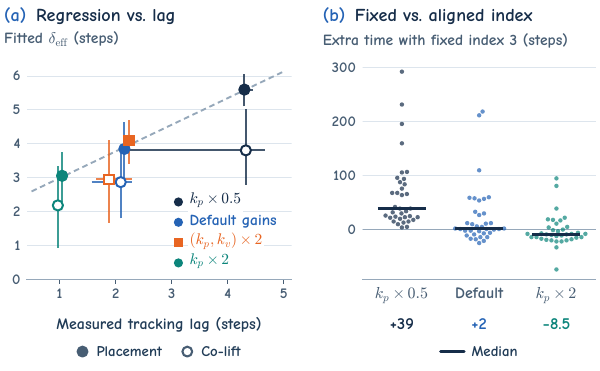}
\caption{Effect of the tracking lag. (a)~Effective regression $\delta_{\mathrm{eff}}$ fitted from completion times against tracking lag measured on $s{=}10$ rollouts when the actuator gains are changed at the restored state (95\% bootstrap CIs). Lag uses all 40 points per condition and the fit uses points passing both horizons (\cref{tab:cost}). The dashed line fits the three placement conditions that vary only $k_p$, and squares double both $k_p$ and $k_v$. (b)~Placement: completion time of a fixed resume index of 3 minus that of chunk alignment at each query, per point where both complete; horizontal bars mark medians. A fixed index matched to the default lag is slower when the lag grows.}
\label{fig:gain}
\end{figure}

\textbf{Direct measurements.} The measured chunks confirm the regression of about four control steps that the model fit infers from completion times, and the repeated commands stall the physical arm. On the $s{=}10$ placement runs of \cref{sec:obs}, chunk alignment~\cref{eq:align} with shifts up to 30 gives a positive estimated chunk lag $\hat\delta$ in 88\% of 3165 switches, with a median of 4 control steps. Over the five control steps after a switch, the commanded state should advance by about five steps of the plan, yet estimated command progress moves back by 0.58 steps, losing about 5.6 steps. The arm trajectory shows the effect of these repeated commands. In full $s{=}10$ episodes of ACT on the test seeds, the commanded state stays about three control steps ahead of the observed state before a switch, and this difference pulls the joints forward. After a restart, the commanded state falls behind the observed state, so the actuators no longer pull the joints forward. As a result, the arm rarely moves backward (10\% of control steps after a switch against 1\% elsewhere) and nearly stops instead, advancing at most 39\% of its prior speed in the first control step after a switch and moving back in three of the five tasks. Notably, the median estimated chunk lag of four control steps exceeds this tracking lag of three, since the trained policies start their new chunks at or slightly behind the observed state even though the commands in the demonstrations stay ahead of the observed joints.

\textbf{Effect of the tracking lag.} A smaller tracking lag produces a smaller regression. The measurements above link progress regression to the tracking lag, so we intervene on the lag directly. We scale the stiffness $k_p$ of all arm actuators (\cref{eq:servo} in Appendix~\ref{app:cost}) by 0.5, 1 and 2 from the restored state on, which gives a tracking lag of 4.3, 2.2 and 1.0 control steps. On 40 placement points, $\delta_{\mathrm{eff}}$ falls from 5.6 to 3.9 to 3.1 control steps as the lag falls (\cref{fig:gain}a), and 40 co-lifting points show the same order with wider intervals (\cref{tab:cost}). To separate the lag from the stiffness itself, a fourth condition doubles both the stiffness $k_p$ and the damping $k_v$, which keeps the default lag. It gives $\delta_{\mathrm{eff}} = 4.1$, close to the default value of 3.9, so the regression follows the lag rather than the stiffness. Still, about two control steps of regression remain as the lag approaches one control step, matching the policy offset noted in the direct measurements.

\textbf{Lag-free state input.} Retraining the policy on a state input without lag leaves the regression almost unchanged. Since the tracking lag drives the regression through the lagging observed state fed to the policy, such retraining is a direct alternative to changing execution. We test this fix by retraining ACT with the official DuoBench recipe while replacing the measured joint positions with the previous commanded state. Even with this lag-free state input, the median of $\hat\delta$ between consecutive chunks barely changes (for both models, 4 control steps on \texttt{transfer\_gate} and 12 under the load of \texttt{carry\_pot}), and $s{=}10$ becomes only 5 control steps faster on episodes where both models succeed. A likely reason is that the camera images still show the arm behind the commanded state. Since changing the state input does not eliminate the regression, the execution strategy itself has to skip the previously commanded actions, as ChunkResume does.
\section{Conclusion}

Short execution horizons are meant to improve responsiveness, yet actuator tracking lag makes every restarted chunk repeat previously commanded actions, slowing the robot even at ideally zero inference latency and leading to failures under a step limit. To address this, ChunkResume resumes each new chunk, i.e., it skips the previously commanded actions at the start of this chunk, and before the current chunk runs out it switches to a new chunk only after a plan change or a tracking loss. On DuoBench, ChunkResume recovers most of the lost time and achieves the highest total success rate in full episodes among fixed execution horizons and applicable adaptive methods. On the ALOHA benchmark with released ACT and \pizero{} checkpoints, it recovers most of the success that restarting loses at short execution horizons. It also keeps its success rate under a fixed inference latency on ACT and completes two pick-and-place tasks sooner on a real arm, one of them with moving cubes. The price is a slower reaction. Since ChunkResume keeps the current chunk while the plan stays the same, it reacts to scene changes later than a short execution horizon, although much sooner than a long one. The resume index is thus as important to the execution strategy as the time at which the policy is queried.

\textbf{Limitations.} The analysis applies to absolute joint-position actions tracked by position actuators with a non-zero tracking lag, and delta or velocity actions as well as torque or impedance control may behave differently. The experiments also cover a limited range of settings. The restored-state analysis uses only ACT on two tasks, the ALOHA benchmark covers two tasks, and the inference latency in simulation is emulated as a fixed number of control steps. The real-robot experiments use one arm and two tasks. ChunkResume removes only the part of the regression that appears as a time shift between consecutive chunks. Finally, removing the lag from the joint-state input does not remove the regression (\cref{sec:mechexp}), and both the role of camera images in carrying the lag and the source of the regression that remains at small lags stay open.
 
\FloatBarrier
\bibliographystyle{plainnat}
\bibliography{refs}

\makeatletter\let\section\teai@section\makeatother
\clearpage
\appendix
\beginappendix
\section{Symbols}
\label{app:symbols}
\noindent\begin{minipage}{\linewidth}
\centering
\renewcommand{\arraystretch}{0.88}
\captionof{table}{All symbols}
\label{tab:allsymbols}
\footnotesize
\setlength{\tabcolsep}{4pt}
\begin{tabular}{@{}ll@{}}
\toprule
Symbol & Meaning \\
\midrule
$t$, $n$ & control step and number of arm joints \\
$q^{\mathrm{cmd}}_t, q^{\mathrm{obs}}_t \in \mathbb{R}^n$ & commanded and observed arm joint positions at control step $t$ (radians) \\
$H$, $\K$ & number of actions in a chunk and number of control steps between queries \\
$\Acur$, $\Anew$ & current and new chunks, each an ordered sequence of $H$ actions \\
$A[\cdot]$, $\bar A[\cdot]$ & action of chunk $A$ at a given index and its normalized vector \\
$i$, $j$ & index of the next action in $\Acur$ and index of an action in $\Anew$ \\
$d$, $\ell$, $\delta$ & inference latency, tracking lag and chunk lag $\delta=\ell+d$ (control steps) \\
$\delta_{\mathrm{eff}}$ & continuous regression parameter fitted from completion times (steps) \\
$T$, $N$, $K$ & control steps of a task without and with progress regression and number of restarts \\
$\sigma$, $S$, $h_\sigma$ & shift in chunk alignment (actions), set of feasible shifts and number of actions compared \\
$D(\sigma)$, $D_0(\sigma)$ & mean distance at shift $\sigma$ and its value for an exact repetition \\
$\eta$, $\gamma$ & largest deviation from an exact repetition and smallest $D_0$ at any other shift \\
$\hat\delta$, $r_{\mathrm{plan}}$ & estimated chunk lag (actions) and plan residual $\min_\sigma D(\sigma)/u$ (dimensionless) \\
$\lambda$, $L_t$ & shift in tracking alignment (control steps) and set of feasible shifts \\
$\hat\lambda$, $r_{\mathrm{track}}$ & estimated tracking lag (control steps) and tracking residual (radians) \\
$u$ & median distance between consecutive normalized actions for a given policy \\
$c$, $\epsilon$ & thresholds for plan change (dimensionless) and tracking loss (radians) \\
$w$, $J$ & window length and search limit (control steps) \\
$m$, $b$ & joint inertia, joint damping (Appendix~\ref{app:cost}) \\
$k_p$, $k_v$ & stiffness and damping gains of the actuator \\
$\tau_{\mathrm{L}}$, $v$ & load torque, command velocity \\
\bottomrule
\end{tabular}
\end{minipage}

 \section{Baselines and Variants}
\label{app:baselines}

\textbf{Protocol shared by all baselines.} All adaptive baselines are training-free and change only how many actions of each chunk are executed: the executed chunk is the policy's standard prediction, and any extra samples or forward passes serve only to choose $\K$. Each method chooses a horizon per arm, and both arms execute the smaller one. Methods with free parameters were calibrated on seeds 0--11 (three tasks, 12 episodes each) with at most three configurations, including the published defaults. We kept the configuration with the most successes and used it unchanged on all tasks. Quantities defined per task (PACE $\eta$, AAC $\alpha$, the \piofive{} TDHD threshold $\theta$) are computed for each of the five tasks in the same way, and ACT TDHD uses the median of its three calibrated thresholds. The fixed horizons are $s{=}10$, $s{=}30$ and $s{=}100$ on ACT (chunk 100) and $s{=}15$, $s{=}30$ and $s{=}50$ on \piofive{} (chunk 50), as in the main experiments.

\textbf{PACE}~\cite{nie2026pace} executes the predicted chunk up to its first velocity valley. We smooth the joint speed of each arm along the chunk with a centered moving average of width 5 and accept a valley if its prominence exceeds a per-task threshold $\eta$, if it lies at least 10 steps into the chunk, and if it lies at least 10 steps from other valleys. Without an accepted valley the horizon is 50. We set $\eta$ per task to the 5th percentile of valley prominences in the demonstrations of that task.

\textbf{ChunkTrust}~\cite{huang2026chunktrust} scores candidate horizons $s\in\mathcal{S}$ and executes a quality-weighted choice. Its inter-chunk evidence joins the last $\max(0,W_h-s)$ available steps to the first $s$ steps of the new chunk and measures the coefficient of variation of the joint speed across the seam, and its intra-chunk evidence measures the spectral instability of the denoising velocity. On \piofive{} we use the full selector with the published defaults ($\mathcal{S}=\{10,20,30,40,50\}$, $\lambda=0.5$, $T_{\mathrm{sel}}=0.8$) except $W_h = 30$, selected from $\{30, 60, 90\}$. ACT has no denoising process, so on ACT we use the inter-chunk evidence alone, with $\mathcal{S}=\{10,20,30,50,100\}$, $W_h=60$, $\beta=4$ and $T_{\mathrm{sel}}=0.8$.

\textbf{AAC}~\cite{liang2026adaptive} samples $M$ chunks, computes the action entropy at each future step (a Gaussian over the seven joints plus a Bernoulli term for the gripper), and executes up to the largest increase of the running mean entropy, but at least until the commanded joints have moved by $\alpha$. On \piofive{} the $M=10$ samples come from different initial noise. ACT is deterministic at inference, so we decode $M=20$ latents $z\sim\mathcal{N}(0,I)$ of its CVAE prior and still execute the standard $z=0$ chunk. We set the joint-space $\alpha$ per task to one tenth of the median joint displacement over a chunk-length window of the demonstrations ($\alpha = 0.063$--$0.15$ for ACT and $0.031$--$0.090$ for \piofive{}, depending on the task).

\textbf{TDHD}~\cite{su2026trajectory} predicts two chunks from slightly different inputs and executes until they diverge. With $e_i$ the distance between the two chunks at step $i$ over the seven joints of an arm, the horizon is the first $i \ge k_{\min}$ with $e_i > \theta$ or $e_i/e_{i-1} > r$, clipped to $[k_{\min}, k_{\max}]$. On \piofive{} the two chunks are denoised from noise $z$ and $z+\varepsilon\eta$ with $\varepsilon=0.02$. The original work gives $k_{\max}=25$ but no value for $\theta$ or $r$. Of three calibrated settings, $\theta$ at the 95th percentile of $e_i$ on probe episodes ($0.0028$--$0.0043$) with $r=2$ had the most successes. On ACT the second chunk comes from a perturbed observation (Gaussian noise of $2/255$ on the images and 0.01 on the joint state), and the calibrated setting uses $\theta = 0.037$--$0.038$, $r = 1.5$, $k_{\min}=5$ and $k_{\max}=30$.

\textbf{AutoHorizon}~\cite{wang2026vla} reads the self-attention of the action expert at the third denoising step, averaged over blocks and heads, and applies the published soft-pointer plateau rule (published parameters $0.9$ and $0.3$, $\K\in[1,50]$). In our single-layer ACT the decoder self-attention acts on fixed query embeddings and does not depend on the observation, so the rule returns the full chunk at every query and AutoHorizon reduces to $s{=}100$.

\textbf{DVAC}~\cite{feng2026denoising} estimates the clean action at each of the last $L=5$ denoising steps, sums its variance over these steps across action dimensions at every future index, and executes up to the first step whose variance exceeds the mean plus $\alpha=2$ standard deviations, both pooled over the last five queries ($\K\in[1,50]$). It needs a denoiser and runs on \piofive{} only.

\textbf{Variants of ChunkResume.} The ablation (\cref{fig:abl}) uses two variants with all other settings unchanged. Without the $r_{\mathrm{track}}$ test, ChunkResume switches only when $r_{\mathrm{plan}} > c$ or fewer than $\K$ actions of $\Acur$ remain, and $j = \operatorname{clip}(\hat\delta, 0, J)$ on every switch. Without the $r_{\mathrm{plan}}$ test, ChunkResume switches at every query, and the $r_{\mathrm{track}}$ test only caps $j$ at $\hat\lambda+1$. The restored-state analysis (\cref{sec:sosms}) and the ablation (\cref{sec:sens}) also use ChunkResume without both tests, which resumes every new chunk at $j = \operatorname{clip}(\hat\delta, 0, J)$. Appendix~\ref{app:fixed} fixes $j$ to a constant.

 \section{Lag Measurement and Model Fits}
\label{app:cost}

\textbf{Actuator model.} Each arm joint is driven by a position actuator, and its observed position $q^{\mathrm{obs}}$ follows~\cite{siciliano2009robotics}
\begin{equation}
m\,\ddot q^{\mathrm{obs}} = k_p\big(q^{\mathrm{cmd}} - q^{\mathrm{obs}}\big) - (k_v + b)\,\dot q^{\mathrm{obs}} - \tau_{\mathrm{L}} ,
\label{eq:servo}
\end{equation}
where $m$ is inertia, $k_p$ and $k_v$ are actuator gains, $b$ is joint damping and $\tau_{\mathrm L}$ is the load torque. For $m>0$, $k_p>0$ and $k_v+b>0$, transients decay. With constant load and a ramp command of velocity $v\ne0$, the steady response has $\dot q^{\mathrm{obs}}=v$ and $\ddot q^{\mathrm{obs}}=0$. Thus $q^{\mathrm{cmd}}-q^{\mathrm{obs}}=(k_v+b)v/k_p+\tau_{\mathrm L}/k_p$. Without load the lag is $(k_v+b)/k_p$ seconds. In DuoBench~\cite{duobench} with MuJoCo~\cite{todorov2012mujoco}, $k_v=0.1\,k_p$ and $b\ll k_v$ for all arm joints, giving about 0.10\,s or three steps at 30\,Hz.

\textbf{Measuring the lag.} A 0.1\,rad/s ramp on \texttt{transfer\_gate} without a policy gives a lag of 2.4--2.6 steps across the 14 joints. The simulator reads $q^{\mathrm{obs}}_t$ one step after sending $q^{\mathrm{cmd}}_t$, while holding each command adds about half a step of delay, giving $3-1+0.5=2.5$ logged steps. Halving or doubling only $k_p$ gives 5.5 or 1.0 steps. \Cref{tab:cost} uses this end-of-step convention on policy rollouts. Online, \cref{eq:resid} pairs commands with readings taken before execution, adding one step to the estimated tracking lag (median $\hat\lambda=3$).

\textbf{Fitting the time model.} Corollary~\ref{cor:cost} counts steps to a commanded position. We use its upper bound in \cref{eq:cost} as a model for the time $y_{x,s}$ to a physical event from restored state $x$ at horizon $s$. In $\tilde N_{x,s}=T_x/(1-\delta_{\mathrm{eff}}/s)$, the continuous parameter $\delta_{\mathrm{eff}}$ summarizes the cost per restart across points. It can differ from both the chunk lag $\delta$ and the estimated chunk lag $\hat\delta$ at a particular switch.

\begin{figure}[t]
\centering
\includegraphics[width=\figcol]{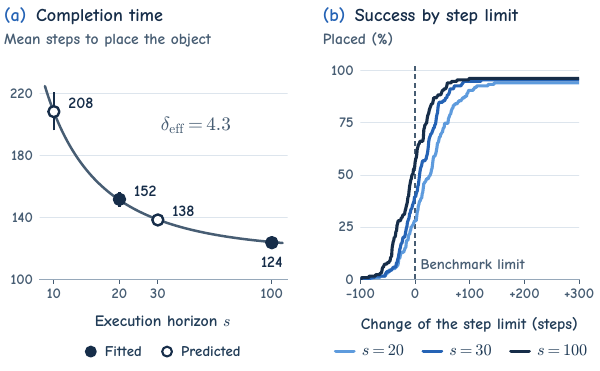}
\caption{(a)~Mean steps to place the object (121 points, 95\% bootstrap CIs). We fit $\delta_{\mathrm{eff}}$ on $s\in\{20,100\}$ (filled) and predict $s\in\{10,30\}$ (hollow). (b)~Fraction of 139 placement runs meeting each deadline, relative to the original step limit.}
\label{fig:cost}
\end{figure}

Taking the ratio for horizons $a<b$ cancels $T_x$. We minimize the squared error in log ratios,
\[
\delta_{\mathrm{eff}} =
\underset{0\le z\le a-10^{-3}}{\arg\min}\;
\sum_x\left[\log\frac{y_{x,a}}{y_{x,b}}-
\log\frac{1-z/b}{1-z/a}\right]^2 .
\]
For \cref{tab:cost}, we set $T_x=y_{x,100}(1-\delta_{\mathrm{eff}}/100)$ to predict the excess at $s=30$ over $s=100$. For \cref{fig:cost}a, we average $y_{x,s}(1-\delta_{\mathrm{eff}}/s)$ over the two fitting horizons for each $x$. We retain points passing all horizons in each comparison. Held-out outcomes determine eligibility, while only the two fitting times enter the estimate.

\begin{table}[t]
\centering
\caption{ACT time model. We fit $\delta_{\mathrm{eff}}$ (steps, 95\% bootstrap CI) on $s\in\{20,100\}$ in the first two rows and $s\in\{10,100\}$ elsewhere. $N_{\rm fit}$ counts complete cases. Lag is the median over all 40 runs at $s=10$ per gain setting. $\Delta$ is the mean excess in steps at $s=30$ over $s=100$ where measured.}
\label{tab:cost}
\footnotesize
\setlength{\tabcolsep}{2.2pt}
\begin{tabular}{lcccccc}
\toprule
Setting & $N_{\rm fit}$ & Lag & $\delta_{\mathrm{eff}}$ & 95\% CI & $\Delta$ pred. & $\Delta$ meas. \\
\midrule
\multicolumn{7}{l}{\emph{Restored states, default gains}} \\
Placement, dev. & 67 & \na & 4.46 & 3.84--5.09 & 15.1 & 15.6 \\
Placement, fresh & 131 & \na & 4.36 & 3.89--4.86 & 14.7 & 14.7 \\
Co-lift & 79 & \na & 2.63 & 2.03--3.27 & 3.7 & 1.8 \\
\midrule
\multicolumn{7}{l}{\emph{Restored states, placement, changed actuator gains}} \\
$k_p\times0.5$ & 32 & 4.3 & 5.60 & 5.10--6.07 & \na & \na \\
default & 36 & 2.2 & 3.85 & 2.77--4.64 & \na & \na \\
$k_p\times2$ & 37 & 1.0 & 3.05 & 2.28--3.77 & \na & \na \\
$k_p,k_v\times2$ & 33 & 2.2 & 4.09 & 3.42--4.71 & \na & \na \\
\midrule
\multicolumn{7}{l}{\emph{Restored states, co-lift, changed actuator gains}} \\
$k_p\times0.5$ & 15 & 4.3 & 3.80 & 2.79--5.04 & \na & \na \\
default & 17 & 2.1 & 2.87 & 1.79--3.91 & \na & \na \\
$k_p\times2$ & 17 & 1.0 & 2.18 & 0.92--3.33 & \na & \na \\
$k_p,k_v\times2$ & 18 & 1.9 & 2.95 & 1.66--4.10 & \na & \na \\
\bottomrule
\end{tabular}
\end{table}

 \clearpage
\section{Choosing the Resume Index}
\label{app:fixed}

\textbf{Fixed resume index on restored states.} On the placement points in \cref{sec:sosms}, we disable both switching tests and replace per-query alignment with a fixed resume index of 3 or 4. At the default gains, an index of 4, close to the fitted $\delta_{\mathrm{eff}}$, recovers 87\% of the placement gap against 97\% for alignment, and an index of 3 recovers 71\%. Under halved stiffness, a fixed index of 3 is slower than per-query alignment by a median of 39 steps on placement points where both pass (35 points, \cref{fig:gain}b), and under doubled stiffness it is slightly faster (median $-8.5$).

\textbf{Fixed resume index with both switching tests.} We next vary the choice of the resume index in full episodes while retaining both switching tests (\cref{sec:sens,tab:fixed}). The fixed index was chosen on the development seeds among 3, 4 and 5 by the number of successes (ACT 100, 117 and 101 of 300, \piofive{} 70, 66 and 76). ChunkResume has more successes in seven of the eight settings. Where both succeed, the fixed index finishes earlier in all eight.

\begin{table}[h]
\centering
\caption{Fixed resume index with both switching tests on confirmation seeds 3100--3199 (three tasks, 300 episodes per setting). Fixed: index 4 on ACT and 5 on \piofive{}. $\Delta$: successes of ChunkResume minus those of the fixed index (paired 95\% confidence interval). Steps: median completion steps of ChunkResume minus those of the fixed index, over the episodes in which both methods succeed.}
\label{tab:fixed}
\footnotesize
\setlength{\tabcolsep}{3.5pt}
\begin{tabular}{llrrrr}
\toprule
Policy & $k_p$ & ChunkResume & Fixed & $\Delta$ & Steps \\
\midrule
ACT & $\times 1$ & 118 & 104 & $+14$ (1, 27) & $+12$ \\
 & $\times 0.5$ & 102 & 96 & $+6$ ($-7$, 19) & $+2$ \\
 & $\times 2$ & 96 & 85 & $+11$ ($-2$, 24) & $+18$ \\
 & $\times 1 \to 0.5$ & 116 & 98 & $+18$ (4, 31) & $+8$ \\
\midrule
\piofive{} & $\times 1$ & 83 & 63 & $+20$ (4, 36) & $+16$ \\
 & $\times 0.5$ & 78 & 71 & $+7$ ($-10$, 24) & $+6$ \\
 & $\times 2$ & 70 & 72 & $-2$ ($-18$, 14) & $+29$ \\
 & $\times 1 \to 0.5$ & 87 & 75 & $+12$ ($-4$, 28) & $+16$ \\
\bottomrule
\end{tabular}
\end{table}

\textbf{Resume index under latency.} When the robot continues moving during inference, even a fixed resume index must account for progress during the delay. We use the same ACT checkpoints and test seeds as in \cref{sec:async}, restricting the comparison to the three shared-object tasks. The first chunk starts at index zero. We then query every ten control steps and switch to every new chunk three steps after the query. We compare four rules (\cref{tab:async_entry}). Latency compensation skips $d=3$ actions. A fixed index of $d+4=7$ also accounts for the median estimated chunk lag at default stiffness without latency (\cref{sec:mechexp}). The other two rules differ in the progress they try to preserve. One follows the motion of the arm, while the other follows the sequence of commands.

\begin{table}[htbp]
\centering
\caption{Resume rules at fixed switch times with ACT ($\K=10$, $d=3$, seeds 2200--2249). Each task has 50 episodes. $\Delta$ is the success rate of chunk alignment minus that of each alternative in percentage points (paired 95\% confidence interval). Steps is the median difference in completion steps in the same order, with the number of pairs that both complete within the limit in parentheses.}
\label{tab:async_entry}
\footnotesize
\setlength{\tabcolsep}{4pt}
\begin{tabular}{lrrrrrr}
\toprule
Resume rule & \texttt{carry} & \texttt{gate} & \texttt{cube} & Total & $\Delta$ (pp) & Steps (pairs) \\
\midrule
Latency compensation & 27 & 1 & 0 & 28 & $+8.0$ $[2.1,14.0]$ & $-33$ (24) \\
Fixed index of 7 & 27 & 11 & 0 & 38 & $+1.3$ $[-4.7,7.4]$ & $+28$ (29) \\
Measured prefix & 30 & 1 & 2 & 33 & $+4.7$ $[-2.0,11.3]$ & $-42$ (24) \\
Chunk alignment & 25 & 12 & 3 & 40 & \textemdash & \textemdash \\
\bottomrule
\end{tabular}
\end{table}

\textbf{Measured motion and commanded progress.} The measured prefix rule adapts the path and endpoint errors of ETCA~\cite{pan2026core} to a fixed switching schedule. We record the 14 arm joint positions after each of the $d$ actions executed during inference. For each $k=0,\ldots,J+d-1$, we linearly resample the first $k+1$ arm targets of the new chunk to $d$ points, including both endpoints. For $k=0$ we repeat the first target. We add the mean Euclidean distance to the recorded positions and the distance at the last point, both in radians. We resume at $j=k+1$ for the lowest sum, breaking ties by proximity to $d$ and then by smaller $j$. This comparison omits ETCA's direction and time terms, rejection and replanning, and blending. Chunk alignment uses \cref{eq:align} on the two normalized 16-dimensional action sequences once the policy returns the new chunk, with a search limit of $J+d=18$ and a window of ten actions.

\begin{samepage}
\textbf{Effect of the time limit.} Chunk alignment succeeds in 16 episodes where measured prefix matching misses the limit, while the reverse holds in nine. Chunk alignment gains 11 successes on \texttt{transfer\_gate} and one on \texttt{transfer\_cube}, but loses five on \texttt{carry\_pot}. Extending each limit by 300 steps raises the total from 33 to 49 for measured prefix matching and from 40 to 41 for chunk alignment. Of the 24 pairs that both complete within the original limits, 22 come from \texttt{carry\_pot}.\par
\end{samepage}

\textbf{Switching tests and stiffness.} Restoring both switching tests lets ChunkResume keep the current chunk or limit the skip. On the same 150 episodes at default stiffness, this raises the success count from 40 to 59. The fixed index of seven finishes a median of 31.5 steps sooner on the 30 pairs that both complete within the limit. Halving the stiffness reduces the success counts from 59 to 53 for ChunkResume, from 38 to 31 for the fixed index and from 28 to 23 for latency compensation.

 \section{Threshold Selection and Implementation Details}
\label{app:gate}

\begin{figure}[t]
\centering
\includegraphics[width=\figcol]{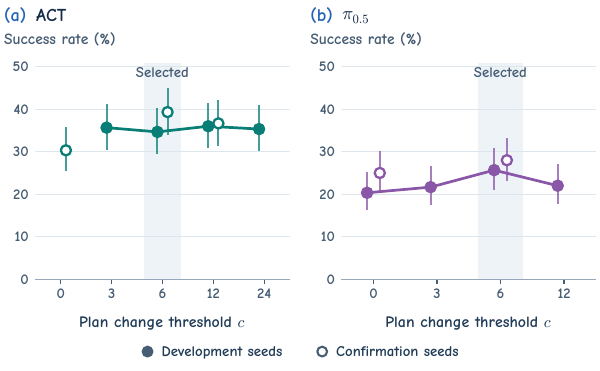}
\caption{Plan change threshold $c$. Success within the benchmark step limit (300 episodes per point, Wilson 95\% intervals) on development seeds 3000--3099 (filled) and confirmation seeds 3100--3199 (hollow), which together select $c$ per policy. $c = 0$ denotes the ablation mode that switches at every query (disabling the $r_{\mathrm{plan}}$ test).}
\label{fig:gatesens}
\end{figure}

We select $c$ per policy on the development seeds by the most successes, keeping $c = 6$ on a tie and choosing another value only if it also beats $c = 6$ on the confirmation seeds (\cref{fig:gatesens}). On \piofive{}, $c = 6$ succeeds in 77 of 300 development episodes against 61--66 for $c \in \{0, 3, 12\}$, and the confirmation seeds agree (84 at $c = 6$ against 75 without the $r_{\mathrm{plan}}$ test). On ACT, $c \in \{3, 6, 12, 24\}$ lie within four successes of each other (104 to 108 of 300), and $c = 12$ is highest on the development seeds but not on the confirmation seeds (110 vs.\ 118 for $c = 6$), so $c = 6$ is kept for both policies.

\begin{algorithm}[!t]
\caption{ChunkResume at one query}
\label{alg:sos}
\small
\begin{algorithmic}[1]
\Require Current chunk $\Acur$, next index $i$, new chunk $\Anew$, control step $t$ and joint history
\Require Query interval $\K$, window $w$, search limit $J$, scale $u$ and thresholds $c$ and $\epsilon$
\State $\hat\delta \gets \arg\min_{\sigma \in S} D(\sigma)$ \Comment{chunk alignment, \cref{eq:align}}
\State $r_{\mathrm{plan}} \gets \frac{1}{u}\min_{\sigma \in S} D(\sigma)$
\State $\hat\lambda, r_{\mathrm{track}} \gets$ tracking alignment of the commanded and observed states \hfill (\ref{eq:resid}), skipped if $t < w$
\If{$H-i<\K$} \Comment{running out}
\State $j \gets \operatorname{clip}(\hat\delta, 0, J)$, $\Acur \gets \Anew$, $i \gets j$
\ElsIf{$t\ge w$ \textbf{and} $r_{\mathrm{track}} > \epsilon$} \Comment{tracking loss}
\State $j \gets \operatorname{clip}(\hat\delta, 0, \hat\lambda+1)$, $\Acur \gets \Anew$, $i \gets j$
\ElsIf{$r_{\mathrm{plan}} > c$} \Comment{plan change}
\State $j \gets \operatorname{clip}(\hat\delta, 0, J)$, $\Acur \gets \Anew$, $i \gets j$
\Else \Comment{otherwise keep $\Acur$}
\EndIf
\end{algorithmic}
\end{algorithm}

\textbf{Window and tracking threshold.} The window $w=10$ spans one query interval for ACT. We set $J=15$ to cover shifts several times the median estimated chunk lag of four steps in placement (\cref{sec:mechexp}). On the development seeds, $\epsilon=0.07$\,rad lies between the median tracking residuals with and without a load. The medians on the test seeds fall on the same sides of this threshold (\cref{fig:stall}).

\textbf{Action scale.} Before evaluation we pool distances between consecutive normalized actions within predicted chunks and fix their median $u$ for each policy and benchmark. On DuoBench, ACT uses 200 rollouts each of \texttt{carry\_pot} and \texttt{transfer\_gate} ($u=0.06039$). For \piofive{}, we use ten rollouts each of these two tasks and \texttt{transfer\_cube} ($u=0.04140$). We use the action normalization of each checkpoint. Appendix~\ref{app:aloha} gives the ALOHA values.

\textbf{Pseudocode.} \Cref{alg:sos} gives ChunkResume at one query. It first computes the four quantities of \cref{sec:sos} and then applies \cref{eq:resume}. The search covers the feasible shifts $S=\{\sigma\in\mathbb Z: |\sigma|\le J,\ 0\le i-\sigma<H\}$, and each shift compares the first $h_\sigma=\min(w,H-i+\sigma)$ actions of $\Anew$. Tracking alignment searches the shifts $L_t=\{0,1,\dots,\min(J,t-w)\}$ that have enough history. When all actions of $\Acur$ have been executed, we write $i=H$.

\textbf{Implementation details.} In synchronous execution we use $1\le J$, $1\le w\le H$ and $H\ge \K+J$. Even after skipping $J$ actions, the new chunk then covers the next $\K$ control steps. The asynchronous setting extends this requirement by $d$ steps (\cref{sec:async}). The first chunk starts at index zero. In \cref{alg:sos}, $t$ denotes the control step at which the policy returns $\Anew$. For a query at step $t_q$ with delay $d$, we evaluate \cref{eq:resid} at $t=t_q+d$. The implementation uses a tie tolerance of $10^{-12}$ on its distance scores. In \cref{eq:align}, ties go to the smallest $|\sigma|$ and then to the positive shift, and in \cref{eq:resid}, ties go to the smallest shift. ChunkResume skips tracking alignment while fewer than $w$ control steps of history exist. A negative $\hat\delta$ means that the new chunk starts ahead of the current chunk, and the clipping in \cref{alg:sos} then starts the new chunk at its first action. At $i=H$, the constraint $i-\sigma<H$ excludes zero, so even the smallest feasible shift skips one action. A switch because $\Acur$ runs out takes priority over the limit $\hat\lambda+1$. If there is no true overlap, the executor can therefore skip an action it has never issued. The limit $\hat\lambda+1$ allows one action beyond the estimated tracking lag to keep targets close to the arm. This extra action is a heuristic, separate from the sampling convention in \cref{eq:resid}. In a synchronous query we compare at most $(2J+1)w$ action pairs and $(J+1)w$ joint-position pairs. The latter require up to $(J+1)w$ evaluations of the $\ell_1$ norm for the search and $w$ evaluations of the $\ell_2$ norm at the best shift. In our Python implementation, one query takes 0.15\,ms on one core of a laptop CPU (Apple M5 Pro), under 0.5\% of a 33\,ms control step.

\textbf{Limited tracking history.} Consider one moving joint, with $q^{\mathrm{cmd}}_{t'}=0.02\max(t'+1,0)$ rad and $q^{\mathrm{obs}}_{t'-1}=q^{\mathrm{cmd}}_{t'-5}$, extending the command history by zeros before the episode. The tracking lag is four steps. Without prefilled history, the first query after startup at $t=w=\K=10$ admits only $\lambda=0$. The residual is $0.02(1+2+3+4+5+5+5+5+5+5)/10=0.08$ rad. This exceeds $\epsilon=0.07$ rad even though tracking follows the assumed delay exactly. With enough actions left, an estimated chunk lag of four is then limited to a resume index of one. On the uninterrupted ramp, the correct shift of five first becomes eligible at $t=15$, giving zero residual.
 \section{Variants of ChunkResume}
\label{app:variants}

\textbf{Query and switch times.} With fixed delay $0<d<\K$, the first chunk starts immediately and the policy returns the next one at $\K+d$. If every new chunk triggers a switch, later switches are $\K$ steps apart, with only $\K-d$ actions of the current chunk executed before the next query. Applying Proposition~\ref{prop:regress} at that query requires $\K-d\ge\ell+1$ in addition to the same plan. For $\K=10$ and $d=6$, this requires $\ell\le3$. The first interval then also differs from the constant interval assumed in \cref{eq:cost}.

\Cref{tab:variants} lists the variants of ChunkResume in the experiments. The synchronous and asynchronous variants decide whether to switch once the policy returns a new chunk. The two variants with RTC switch at every query, so these two variants test resuming without the $r_{\mathrm{plan}}$ test.

For the real-robot measurements in \cref{fig:realabba}a and c, we align six-action windows over shifts of up to eight steps. We keep windows with at least four valid reference actions and a joint-space path length of at least $3^\circ$ to avoid ambiguous matches during pauses.

\textbf{Estimating $\sigma$ on the real robot.} On the robot, $\sigma$ starts at zero. After each switch, ChunkResume aligns the new chunk with the current chunk over nine actions that start six actions after the switch, where the guidance no longer holds the new chunk on the current chunk. The shift used at this switch plus the shift found by the alignment gives one estimate of the regression. Estimates are skipped while the arm hardly moves, since the alignment is then ambiguous, and $\sigma$ is the median of the last three estimates, clipped to six control steps.

\begin{table*}[t]
\caption{Variants of ChunkResume. $d$ is the inference latency in control steps.}
\label{tab:variants}
\centering
\footnotesize
\renewcommand{\arraystretch}{1.18}
\begin{tabular}{@{}p{0.17\textwidth} p{0.13\textwidth} p{0.43\textwidth} p{0.19\textwidth}@{}}
\toprule
\textbf{Variant} & \textbf{Section} & \textbf{Resume index} & \textbf{Switch} \\
\midrule
Synchronous & \ref{sec:compare}, \ref{sec:aloha}, \ref{sec:sens}, \ref{sec:analysis} & $\hat\delta$ clipped to $[0,J]$, capped at $\hat\lambda+1$ on a tracking-triggered switch & $r_{\mathrm{plan}}$ and $r_{\mathrm{track}}$ tests, or when $\Acur$ runs out \\
Asynchronous & \ref{sec:async} & Same rule with $J+d$ in place of $J$ & same tests once the policy returns the new chunk \\
With RTC, simulation & \ref{sec:async} & $d+\sigma$, with $\sigma$ clipped to $[0,\min(J,i)]$ and capped at $\hat\lambda+1$ on tracking loss & every query \\
With RTC, real robot & \ref{sec:real} & $d+\sigma$, with $\sigma$ the median of the last three valid estimates clipped to $[0,6]$ & every query \\
\bottomrule
\end{tabular}
\end{table*}

 \section{ALOHA Experiment Details}
\label{app:aloha}

This appendix gives the details of \cref{sec:aloha}. ALOHA has two arms with six joints and a gripper each and runs at 50\,Hz in MuJoCo~\cite{todorov2012mujoco}. Each action is a vector of absolute joint targets. Position actuators track these targets, so the observed state lags behind the commanded state as in the main benchmark. ACT uses the original checkpoint of each task. \pizero{} runs in its original implementation with its own observation processing. Both restarting and ChunkResume query every $s$ control steps, while restarting begins each new chunk at its first action.

\textbf{Typical action distance $u$.} We use 20 calibration seeds (500--519) per task at $s=30$. Pooling the two ACT tasks gives $u=0.04719$, and Transfer Cube gives $u=0.05355$ for \pizero{}. With the $u$ of the main ACT experiments instead of the measured one, ChunkResume with $s{=}10$ succeeds in 152 Transfer Cube episodes with ACT and in 151 with \pizero{}. Both paired intervals to the measured value of $u$ include zero.

\textbf{Comparison with executing the whole chunk.} In \cref{tab:aloha}, the paired 95\% confidence interval of ChunkResume against executing the whole chunk includes zero at every tested horizon on ACT Transfer Cube, at $s{=}25$ and $s{=}10$ on \pizero{} Transfer Cube, and down to $s{=}10$ on ACT Insertion.
 \section{Proofs}
\label{app:proofs}

\begin{proof}[Proof of Proposition~\ref{prop:regress}]
Let $\Acur[i]$ be the next action at the query. By \cref{asm:plan},
\begin{equation*}
\Anew[j]=\Acur[i-\ell+j] \qquad \text{for all } j\ge 0 \text{ with } i-\ell+j<H .
\end{equation*}
During inference the robot executes $d$ further actions of $\Acur$. When the policy returns $\Anew$, the next index is therefore
\begin{equation*}
i' = i+d \le H ,
\end{equation*}
where $i'=H$ means that all actions of $\Acur$ have been executed. Substituting $i=i'-d$ and $\delta=\ell+d$ gives
\begin{equation}
\Anew[j]=\Acur[i'-\delta+j] \qquad \text{for all } j\ge 0 \text{ with } i'-\delta+j<H .
\label{eq:overlap}
\end{equation}
Since $i'\le H$, this range includes $j=0,\dots,\delta-1$. The corresponding actions
\begin{equation*}
\Acur[i'-\delta],\ \dots,\ \Acur[i'-1]
\end{equation*}
are the last $\delta$ commands issued before the policy returns $\Anew$. They all belong to consecutive executed actions of $\Acur$, since at least $\ell+1$ such actions precede the query and $d$ follow it.
\end{proof}

For $i'<H$, setting $j=\delta$ in \cref{eq:overlap} gives $\Anew[\delta]=\Acur[i']$, i.e., resuming at $\delta$ continues the plan at the next action. \Cref{sec:sos} writes $i$ for this index.

\begin{proof}[Proof of Corollary~\ref{cor:cost}]
Count the progress of the task from 1, so that the task ends when the progress reaches $T$. We number the chunks $k = 0, \dots, K$ in the order in which the robot executes them. Let $s_k>\delta$ be the number of control steps that the robot spends on chunk $k<K$ before the next restart, and let
\begin{equation*}
P_k = \sum_{m=0}^{k-1} (s_m-\delta) , \qquad P_0 = 0 .
\end{equation*}

\emph{Progress of each chunk.} We show by induction that chunk $k$ executes the actions with progress
\begin{equation}
P_k+1,\ P_k+2,\ \dots
\label{eq:chunkprog}
\end{equation}
Chunk $0$ starts the task at index $0$, which is \cref{eq:chunkprog} for $k = 0$. Suppose that \cref{eq:chunkprog} holds for chunk $k<K$, which then ends at progress $P_k+s_k$. By Proposition~\ref{prop:regress}, the first $\delta$ actions of chunk $k+1$ repeat the last $\delta$ commands of chunk $k$. Beyond this prefix, chunk $k+1$ continues the same plan by \cref{asm:plan}. Chunk $k+1$ thus starts at
\begin{equation*}
P_k+s_k-\delta+1 = P_{k+1}+1 .
\end{equation*}

\emph{Control steps of the task.} Chunks $0,\dots,K-1$ take $\sum_{k=0}^{K-1}s_k = P_K+\delta K$ control steps. The last chunk starts at progress $P_K+1$. For $K\ge1$, the task is not complete at the last restart, so $T>P_{K-1}+s_{K-1}=P_K+\delta$ and the last chunk continues beyond its repeated prefix. It needs $T-P_K$ control steps to reach $T$, which also holds for $K=0$. The task therefore takes
\begin{align*}
N &= (P_K+\delta K) + (T-P_K) \\
&= T+\delta K
\end{align*}
control steps.
\end{proof}

\subsection*{Restarts at a constant interval}
Corollary~\ref{cor:cost} allows the interval between restarts to change. If the robot restarts every $\K$ control steps with $\delta<\K$, then $T$, $\K$ and $\delta$ also determine the number of restarts $K$. Write
\begin{equation*}
g = \K - \delta > 0 ,
\end{equation*}
so that $P_k=kg$ and chunk $k$ ends at progress $kg+\K$ if the task is not complete earlier. The progress first reaches $T$ in the first chunk $k$ with $kg + \K \ge T$, so the number of restarts is
\begin{equation*}
K = \min\{k \in \mathbb{Z}_{\ge 0} : kg + \K \ge T\} = \max\!\Big(0, \Big\lceil \frac{T-\K}{g} \Big\rceil\Big) .
\end{equation*}

\emph{Lower and upper bounds.} The number of control steps satisfies
\begin{equation}
\frac{(T-\delta)\,\K}{\K-\delta} \;\le\; N \;\le\; \frac{T\,\K}{\K-\delta} ,
\label{eq:cost}
\end{equation}
which we prove in two cases.

If $T \le \K$, then $K = 0$ and $N = T$. The lower bound of \cref{eq:cost} holds since
\begin{equation*}
\frac{(T-\delta)\,\K}{g} \le T
\iff (T-\delta)\,\K \le T\,(\K-\delta)
\iff \delta\,T \le \delta\,\K ,
\end{equation*}
and the last inequality follows from $\delta \ge 0$ and $T \le \K$. The upper bound holds since $g \le \K$ gives
\begin{equation*}
T \le \frac{T\,\K}{g} .
\end{equation*}

If $T > \K$, then $K = \lceil (T-\K)/g \rceil$, and the definition of the ceiling gives
\begin{equation*}
\frac{T-\K}{g} \;\le\; K \;<\; \frac{T-\K}{g} + 1 = \frac{T-\delta}{g} .
\end{equation*}
For the lower bound, $N = T + \delta\,K$ gives
\begin{align*}
N &\ge T + \frac{\delta\,(T-\K)}{g} \\
&= \frac{T\,(\K-\delta) + \delta\,T - \delta\,\K}{g} \\
&= \frac{(T-\delta)\,\K}{g} .
\end{align*}
Since $\delta \ge 0$, the upper limit of $K$ gives
\begin{align*}
N &\le T + \frac{\delta\,(T-\delta)}{g} \\
&= \frac{T\,(\K-\delta) + \delta\,T - \delta^2}{g} \\
&= \frac{T\,\K - \delta^2}{g} \\
&\le \frac{T\,\K}{g} .
\end{align*}
Both cases give \cref{eq:cost}.

The lower bound of \cref{eq:cost} is reached whenever $(T-\K)/g$ is a non-negative integer. The two bounds differ by
\begin{equation*}
\frac{T\,\K}{g} - \frac{(T-\delta)\,\K}{g} = \frac{\delta\,\K}{\K-\delta} ,
\end{equation*}
which is at most $2\delta$ for $\K \ge 2\delta$.

\subsection*{Robustness of chunk alignment}
Proposition~\ref{prop:align} concerns the exact minimizer of \cref{eq:align} in normalized action space. Both conclusions require a full window at the true shift, and the second also requires sufficient separation from the other candidates.

\begin{proof}[Proof of Proposition~\ref{prop:align}]
Write
\begin{equation*}
X_j = \bar A_{\mathrm{cur}}[i-\delta+j] \qquad \text{for } 0 \le j < w
\end{equation*}
for the actions of the current chunk that the new chunk repeats. Since $h_\delta = w$, every $X_j$ lies inside $\Acur$. Let
\begin{equation*}
D_0(\sigma) = \frac{1}{h_\sigma}\sum_{j=0}^{h_\sigma-1} \big\| X_j - \bar A_{\mathrm{cur}}[i-\sigma+j] \big\|_2
\end{equation*}
be the value of $D(\sigma)$ for a new chunk that repeats these actions exactly. It is defined for every shift $\sigma \in S$, including shifts with $h_\sigma < w$, and satisfies $D_0(\delta) = 0$. By definition, $\gamma = \min_{\sigma\in S,\,\sigma\neq\delta} D_0(\sigma)$, with $\gamma=\infty$ if $S$ contains no other shift.

\emph{$D$ stays close to $D_0$.} Fix a shift $\sigma \in S$ and an index $0 \le j < h_\sigma$, and write $Y = \bar A_{\mathrm{cur}}[i-\sigma+j]$. The triangle inequality gives
\begin{equation*}
\Big|\, \big\|\bar A_{\mathrm{new}}[j] - Y\big\|_2 - \big\|X_j - Y\big\|_2 \,\Big| \;\le\; \big\|\bar A_{\mathrm{new}}[j] - X_j\big\|_2 \;\le\; \eta ,
\end{equation*}
where the last inequality is the definition of $\eta$, which covers this index since $j < h_\sigma \le w$. Averaging over the $h_\sigma$ compared actions in \cref{eq:align} gives
\begin{equation}
|D(\sigma) - D_0(\sigma)| \le \eta \qquad \text{for every } \sigma \in S .
\label{eq:dclose}
\end{equation}

\emph{Bound on the plan residual.} At the correct shift, \cref{eq:dclose} and $D_0(\delta) = 0$ give
\begin{equation*}
D(\delta) \le D_0(\delta) + \eta = \eta .
\end{equation*}
Since $\delta\in S$, the smallest distance is at most $D(\delta)$, so
\begin{equation*}
r_{\mathrm{plan}} = \frac{1}{u}\min_{\sigma\in S}D(\sigma) \le \frac{D(\delta)}{u} \le \frac{\eta}{u} .
\end{equation*}

\emph{The minimizer.} Now let $\eta<\gamma/2$. At every other shift $\sigma \ne \delta$, \cref{eq:dclose} and the definition of $\gamma$ give
\begin{equation*}
D(\sigma) \;\ge\; D_0(\sigma) - \eta \;\ge\; \gamma - \eta \;>\; \eta .
\end{equation*}

Hence $D(\sigma) > \eta \ge D(\delta)$ for every $\sigma \ne \delta$. The shift $\delta$ is thus the unique minimizer of $D$ in \cref{eq:align}, i.e., $\hat\delta = \delta$.
\end{proof}

When $\eta<\gamma/2$, $0\le\delta<w$ and $i<H$, the bound $\eta$ also applies to the action executed at a switch that uses $j=\hat\delta$. In this case, $\|\bar A_{\mathrm{new}}[\hat\delta]-\bar A_{\mathrm{cur}}[i]\|_2\le\eta$ since $\hat\delta=\delta$. At $i=H$, a feasible shift $\delta<w$ has $h_\delta=\delta<w$ and falls outside the proposition. A one-action match can have zero error even when the next actions diverge. For the implementation, a sufficient condition is that $\gamma-2\eta$ exceed the tie tolerance plus an upper bound on the numerical error in each score difference.
 \end{document}

%% file: chapters/00_front/abstract-jf.tex
Action chunking has become a prevalent paradigm for deploying learned visuomotor policies, in which robots execute a sequence of predicted actions before replanning from new observations. 
We identify a phenomenon called \newterm{progress regression}, where robots repeatedly execute previously commanded actions at every switch to a new chunk. Due to the physical dynamics of robotic actuators, the observed robot state lags behind the commanded state, and replanning from this lagging observation can therefore generate actions corresponding to a previous and obsolete state.
Progress regression persists even for an ideal policy with zero inference latency, and is exacerbated by the inference latency of practical policies.
Consequently, short-horizon replanning, intended to improve responsiveness, can paradoxically compromise execution efficiency and task success rates, and the existing methods that reduce inference latency or adapt execution horizons leave progress regression largely unaddressed.
To overcome this, we propose \newterm{ChunkResume}, a training-free execution strategy that preserves task progress at chunk transitions. 
Rather than \newterm{restarting} each newly predicted action chunk, ChunkResume estimates the temporal alignment between the current chunk and the next one and \newterm{resumes} the new chunk at the action that matches the current command, thereby avoiding execution of previously commanded actions.
Across seven simulated bimanual tasks from two benchmarks, ChunkResume improves short-horizon replanning with ACT, \pizero{} and \piofive{}, and on five of them it queries the policy as often as short horizons, runs nearly as fast as long horizons and achieves the highest total success among applicable fixed-horizon and adaptive execution baselines. 
Real-world experiments with \piofive{} under real-time chunking show that ChunkResume substantially mitigates progress regression and reduces task completion time.

%% file: chapters/00_front/teaser_caption.tex
Replanning is not free, even at ideally zero inference latency. (a)~ACT on the \texttt{transfer\_gate} task, started twice from the same initial state with ideally zero inference latency. At each control step, the robot executes one action of the current chunk as its joint command, and at each query the policy returns a new chunk. The short execution horizon $s{=}10$ executes 10 actions of each chunk before the next query, and the long execution horizon $s{=}100$ executes 100. The task must be completed within a step limit of 523 control steps. The short horizon completes it only at control step 626, after this limit, whereas the long horizon completes it at control step 455. (b)~Each row is one chunk, and each square is one action. At each switch, the observed robot state lags a few control steps behind the commanded state. Since the policy replans from this observed state, a new chunk that restarts at its first action repeats previously commanded actions at every switch, i.e., \newterm{progress regression}. In contrast, ChunkResume skips the repeated actions and resumes the new chunk at the action that matches the current command. (c)~Success rate pooled over ACT and \piofive{} (five tasks, 250 episodes per policy and method, Table~\ref{tab:full}), where ChunkResume achieves the highest success rate.